%% file: main.tex
\documentclass[onecolumn]{article}

\usepackage[letterpaper,hmargin=0.85in,vmargin=1in]{geometry}
\usepackage[T1]{fontenc}

\usepackage{xcolor}
\usepackage[normalem]{ulem} %
\usepackage{microtype}
\usepackage{etoolbox}
\usepackage{parskip}
\usepackage{amsmath,amssymb,mathtools,amsthm}
\usepackage[authoryear]{natbib}

\input{math_commands.tex}

\usepackage{booktabs}
\usepackage{colortbl}
\usepackage{subcaption}
\usepackage{float}
\usepackage{graphicx}
\InputIfFileExists{draft-local}{}{}
\usepackage{wrapfig}
\usepackage{needspace}
\usepackage{tabularx}
\usepackage[export]{adjustbox}
\newcolumntype{Y}{>{\centering\arraybackslash}X}
\usepackage{titletoc} %
\usepackage[colorlinks=true,linkcolor=blue,citecolor=blue,urlcolor=blue]{hyperref}
\usepackage[capitalize,noabbrev]{cleveref}
\usepackage{xurl} %
\usepackage{xspace}
\usepackage{tikz}
\usepackage{enumitem}
\usepackage{placeins}
\renewcommand{\bottomfraction}{0.45}

\newtoggle{comments}
\togglefalse{comments}

\iftoggle{comments}{
  \newcommand{\AG}[1]{\textcolor{magenta}{[AG: #1]}}
  \newcommand{\AB}[1]{\textcolor{orange}{[AB: #1]}}
  \newcommand{\NS}[1]{\textcolor{brown}{[NS: #1]}}
  \newcommand{\JP}[1]{\textcolor{red}{[JP: #1]}}
  \newcommand{\LM}[1]{\textcolor{green}{[LM: #1]}}
  \newcommand{\RR}[1]{\textcolor{orange}{[RR: #1]}}
  \newcommand{\AAF}[1]{\textcolor{blue}{[AAF: #1]}}
}{
  \newcommand{\AG}[1]{}
  \newcommand{\AB}[1]{}
  \newcommand{\NS}[1]{}
  \newcommand{\JP}[1]{}
  \newcommand{\LM}[1]{}
  \newcommand{\RR}[1]{}
  \newcommand{\AAF}[1]{}
}

\colorlet{newtext}{black}

\DeclareRobustCommand{\qdecay}{\texttt{QDecay}\xspace}
\DeclareRobustCommand{\nope}{\texttt{NoPE}\xspace}
\DeclareRobustCommand{\rope}{\texttt{RoPE}\xspace}
\DeclareRobustCommand{\alibi}{\texttt{ALiBi}\xspace}
\DeclareRobustCommand{\fox}{\texttt{FoX}\xspace}
\DeclareRobustCommand{\wall}{\texttt{Wall}\xspace}
\DeclareRobustCommand{\pathpe}{\texttt{PaTH}\xspace}
\DeclareRobustCommand{\nape}{\texttt{NAPE}\xspace}

\title{Learning When to Forget at Long Contexts}
\date{}
\hypersetup{pdftitle={Learning When to Forget at Long Contexts}}

\newcommand{\affiliationlogo}[4]{%
  \raisebox{.65em}{\scriptsize #1}\,\href{#2}{%
    \raisebox{\dimexpr.45em-.5\height\relax}{%
      \includegraphics[height=#3]{figures/affiliations/#4}}}}
\author{%
  Jatin Prakash\textsuperscript{1,2}\thanks{Equal contribution.\quad
    \textsuperscript{\textdagger}Work done while at Cartesia.\quad
    \textsuperscript{\textdaggerdbl}Correspondence:
    \href{mailto:jatin.prakash@nyu.edu}{\nolinkurl{jatin.prakash@nyu.edu}}.}%
    \textsuperscript{\textdagger}\quad
  Aviv Bick\textsuperscript{3}\footnotemark[1]\quad
  Luke McDermott\textsuperscript{1,4\textdagger}\\[.45em]
  Rajesh Ranganath\textsuperscript{2}\quad
  Albert Gu\textsuperscript{1,3}\quad
  Nimit Sohoni\textsuperscript{1}\\[.8em]
  \affiliationlogo{1}{https://cartesia.ai}{1em}{cartesia.pdf}\qquad
  \affiliationlogo{2}{https://www.nyu.edu}{1.25em}{nyu.pdf}\qquad
  \affiliationlogo{3}{https://www.cmu.edu}{1.3em}{cmu.pdf}\qquad
  \affiliationlogo{4}{https://ucsd.edu}{1.15em}{ucsd.png}}
\hypersetup{pdfauthor={Jatin Prakash, Aviv Bick, Luke McDermott, Rajesh Ranganath,
  Albert Gu, Nimit Sohoni}}

\makeatletter
\renewcommand{\@maketitle}{%
  \vspace*{1.5em}%
  {\centering
   {\LARGE \@title\par}
   \vspace{2em}%
   {\large
    \def\@makefnmark{\textsuperscript{\normalfont\@thefnmark}}%
    \begin{tabular}{@{}c@{}}\@author\end{tabular}\par}}%
  \vspace{2.5em}}
\makeatother

\begin{document}

\maketitle

\input{sections/00-abstract}
\input{sections/01-intro}

\input{sections/02-background}

\input{sections/04-related-work}

\input{sections/03-method}

\input{sections/05-experiments}

\input{sections/08-future-work}

\subsubsection*{Acknowledgments}
We thank Arshia Afzal, Jinwoo Kim, Sara Dragutinovic, Anirudh Buvanesh, Saksham Rastogi (\texttt{pogs}), Aastha Jain, Neelabh Madan, Daman Arora, Siddharth Grover, Atharv Sonwane for super useful discussion and feedback.

JP additionally thanks the wonderful staff at
\href{https://maps.app.goo.gl/wVVfQDwguD8hhuJD6}{FlyWheel Coffee Roasters},
\href{https://maps.app.goo.gl/9VnqLz7GGJERuaJ78}{Farley's Coffeehouse},
\href{https://maps.app.goo.gl/rXE4pj6LpC7VPGUc8}{Picky Barista},
and
\href{https://maps.app.goo.gl/WRSiitcFK6Rh2CE18}{Zelma's Caffe},
where a lot of this work was done.

This work was partly supported by the NIH/NHLBI Award R01HL148248, NSF Award 1922658
NRT-HDR: FUTURE Foundations, Translation, and Responsibility for Data Science, NSF CAREER
Award 2145542, ONR N00014-23-1-2634, NIH R01CA296388, NSF 2404476, Optum, the Gates
Foundation, and Apple.
This work was also supported by the Institute of Information \& Communications Technology Planning \& Evaluation (IITP) with a grant funded by the Ministry of Science and
ICT (MSIT) of the Republic of Korea in connection with the Global AI Frontier Lab International
Collaborative Research Agreement.
(No. RS-2024-00469482 \& RS-2024-00509279).

\FloatBarrier
\bibliographystyle{plainnat}
\bibliography{references}

\clearpage
\appendix
\crefalias{section}{appendix}
\crefalias{subsection}{subappendix}
\crefalias{subsubsection}{subsubappendix}
\renewcommand{\topfraction}{0.9}
\renewcommand{\bottomfraction}{0.8}
\renewcommand{\textfraction}{0.1}
\renewcommand{\floatpagefraction}{0.8}
\setcounter{topnumber}{4}
\setcounter{bottomnumber}{2}
\setcounter{totalnumber}{6}
\input{sections/06-ablations}

\input{sections/07-appendix}

\end{document}

%% file: math_commands.tex
\usepackage{amsmath,amsfonts,bm}

\def\eqref#1{equation~\ref{#1}}

\def\1{\bm{1}}

\def\vk{{\bm{k}}}

\def\vo{{\bm{o}}}

\def\vq{{\bm{q}}}

\def\vv{{\bm{v}}}
\def\vw{{\bm{w}}}
\def\vx{{\bm{x}}}

\def\mI{{\bm{I}}}

\def\mM{{\bm{M}}}

\def\mR{{\bm{R}}}

\DeclareMathAlphabet{\mathsfit}{\encodingdefault}{\sfdefault}{m}{sl}
\SetMathAlphabet{\mathsfit}{bold}{\encodingdefault}{\sfdefault}{bx}{n}

\newcommand{\sigmoid}{\sigma}

%% file: sections/00-abstract.tex
\begin{abstract}
\noindent 
Decay-based position encodings such as \alibi and \fox favor nearby tokens by down-weighting distant ones.
This recency bias aids language modeling and extrapolation beyond the training length, where rotation-based encodings such as \rope fail.
However, this bias also makes the model \textit{forget} distant information, hurting recall at long contexts.
At the other extreme, removing the position encoding entirely (\nope) keeps every token reachable, but without any recency bias language modeling suffers.
Neither approach suits every query token: some need local context, others need distant information.
Since attention keeps every past token in the cache already, each query could set its own decay at read time.
To do just that, we introduce \textbf{Query-Dependent Decay (\qdecay)}, a controller that sets the strength of the decay for each query: keeping it to favor recent tokens, or removing it entirely to recover \nope.
Applied to \alibi, \qdecay keeps perplexity stable through $16\times$ the training length, where every other tested encoding degrades.
On RULER recall tasks, it beats every baseline by at least 17 absolute points at 32K and 64K, and after context extension to 128K, it more than doubles the recall of the strongest baseline.
These gains come at no cost at short context, where \qdecay matches the best tested encodings and outperforms \rope.
\qdecay adds under 0.1\% parameters, and is fully compatible with fast FlashAttention-style algorithms.
Our efficient kernels are available at \url{github.com/bicycleman15/qdecay}.
\end{abstract}

%% file: sections/01-intro.tex
\section{Introduction}

Transformer-based language models \citep{vaswani2017attention} are routinely used on long documents, large codebases, and extended chat conversations.
This requires strong language modeling, extrapolation beyond the training length, and recall of relevant information from anywhere in the context, abilities that depend strongly on the \emph{position encoding}, the component that lets attention tell nearby tokens from distant ones. Existing encodings trade these abilities off against each other.
Rotary position encoding (\rope) \citep{su2024roformer}, the de facto standard,
performs well within the training length but struggles to extrapolate beyond it \citep{press2022train} without further interventions \citep{peng2024yarn}.
Decay-based encodings such as \alibi \citep{press2022train} and \fox \citep{lin2025forgetting} extrapolate further by down-weighting distant tokens, but can make a model ``forget'' relevant information simply because it is far back in the context.
Removing position encodings altogether (\nope) \citep{kazemnejad2023impact} avoids decay, so distant tokens compete equally with recent ones,
preserving long-range recall, but no explicit recency bias hurts language modeling \citep{haviv2022transformer}.\looseness=-1 %

\begin{figure}[t]
    \centering
    \begin{minipage}[b]{0.62\linewidth}
        \centering
        \includegraphics[width=\linewidth]{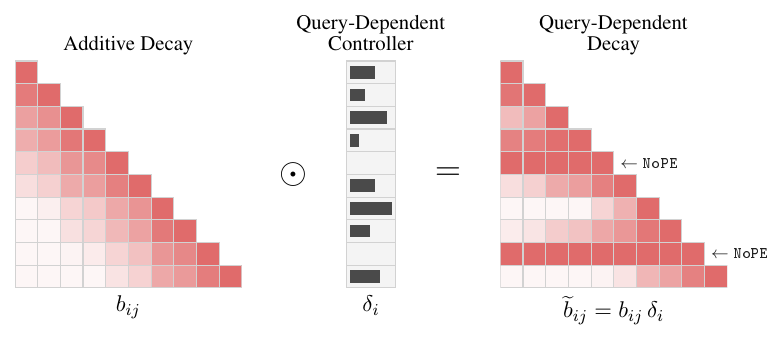}\\[1pt]
        \phantomsubcaption
        \small\textbf{(\thesubfigure)}
    \end{minipage}\hfill
    \begin{minipage}[b]{185bp}
        \centering
        \includegraphics{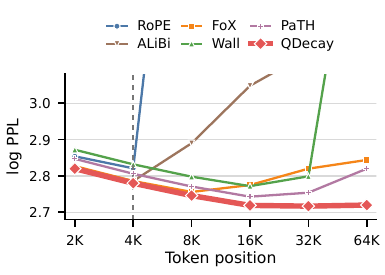}\\[1pt]
        \phantomsubcaption\label{fig:pg19-log-ppl}
        \small\textbf{(\thesubfigure)}
    \end{minipage}\par
    \setlength{\fboxsep}{1pt}
    \caption{
        \textbf{\qdecay scales an additive decay separately for each query at read time.}
        \textbf{(a)} Lighter red indicates a stronger decay (a more negative bias), whereas the darkest red indicates no decay (\nope).
        \textbf{Additive decay:} An additive decay $b_{ij}$ that accumulates decay across tokens and forgets as context grows.
        \textbf{Query-dependent controller:} \qdecay predicts one controller $\delta_i$ per query (row), shown as a bar.
        \textbf{Query-dependent decay:} The elementwise product produces the controlled decay $\widetilde{b}_{ij}$: setting $\delta_i=0$ removes the decay and recovers \nope for query $i$, $\delta_i=1$ leaves it unchanged, and $\delta_i>1$ strengthens it.
        Arrows mark the rows with $\delta_i=0$.
        This results in a \textbf{row-wise variation} in the underlying decay.
        See \Cref{fig:qdecay-softmax-example} (\Cref{app:softmax-example}) for a detailed worked example.
        \textbf{(b)} Cumulative log perplexity on \texttt{pg19} for the 800M models, pretrained at 4K (dashed line). \qdecay is the only encoding whose perplexity keeps falling through 64K (\Cref{sec:extrapolation}).
    }
    \label{fig:bias-matrices-heatmap}
\end{figure}

The right amount of decay, however, differs from token to token. In a long document that ends with a question, most tokens in the document may benefit from attending to the recent past, while the question must reach back to the passage that answers it.
Existing decays such as \alibi and \fox cannot provide this flexibility, since they accumulate with distance regardless of the query.
Yet attention keeps every past token in its cache, meaning each query can decide at read time how much to decay the past.
We propose \textbf{Query-Dependent Decay (\qdecay)}, a simple mechanism that lets each query scale the underlying decay for its own past, acting as a continuous ``turn on or off'' switch: keeping the decay favors recent tokens for language modeling, while turning it off entirely recovers \nope and lets the query recall distant information (\Cref{fig:bias-matrices-heatmap}).
\qdecay can be applied to any existing additive decay, with under 0.1\% additional parameters.

We train models of up to 800M parameters with \qdecay applied to \alibi (\qdecay-\alibi) and find:
\begin{itemize}[leftmargin=*]
    \item \textbf{Stable extrapolation.} Perplexity stays flat through 64K tokens (16$\times$ the training length), while all other tested encodings degrade (\Cref{fig:pg19-log-ppl}).
    \item \textbf{Stronger long-context recall.} On RULER \citep{hsieh2024ruler} it beats every baseline by at least 17 points at 32K and 64K (\Cref{fig:ruler-recall}),
    and after a short extension it more than doubles the strongest baseline's recall at 128K (\Cref{tab:long-context-extension}). The gains carry over to real-world tasks: it is the best encoding in 8 of 9 LongBench \citep{bai2024longbench} settings beyond the training length (\Cref{tab:longbench}). Preventing \qdecay from fully turning off the decay hurts recall, confirming that the gain comes from recovering \nope (\Cref{sec:why-qdecay-works}).
    \item \textbf{No cost at short context.} It matches the best tested encodings and outperforms \rope on standard benchmarks (\Cref{tab:main-results}).
    \item \textbf{Better than hand-designed hybrids.} It outperforms \rope--\nope hybrids that fix in advance which layers use \nope \citep{llama4,cohere2025commanda} in language modeling and long-context recall, and directly replaces \rope in both full-attention and sliding-window + full-attention hybrid models (\Cref{sec:drop-in,app:hybrid-baselines}). 
    \qdecay, in effect, learns its ``own hybrid'',
    favoring \nope in the first layer, contrary to current \rope--\nope designs
    (\Cref{sec:why-qdecay-works}).
\end{itemize}

%% file: sections/02-background.tex
\section{Background}
\label{sec:background}

We first introduce causal attention and then review additive and multiplicative position encodings.

\subsection{Causal Attention}
\label{sec:causal-attention}

For a single attention head, each token at position $i$ is projected into
query, key, and value vectors $\vq_i,\vk_i,\vv_i\in\mathbb{R}^d$.
Causal attention allows each query to attend only to its current and preceding
positions, $j\leq i$.
Given pre-softmax logits $s_{ij}$, the attention weights and output are
\begin{equation}
    w_{ij}
    = \frac{\exp(s_{ij})}{\sum_{t=1}^{i}\exp(s_{it})},
    \qquad j\leq i,
    \qquad
    \vo_i = \sum_{j=1}^{i} w_{ij}\vv_j,
\end{equation}
with $w_{ij}=0$ for $j>i$.
Without positional information, the logits are content-based dot products only, that is
$s_{ij}=\vq_i^\top\vk_j$.
We absorb the usual $1/\sqrt{d}$ scaling into the query notation.

\subsection{Positional Encoding}
\label{sec:positional-encoding}

A position encoding modifies the attention logit between query $i$ and key $j$
through an additive bias $b_{ij}\in\mathbb{R}$ or a multiplicative matrix
$\mM_{ij}\in\mathbb{R}^{d\times d}$:
\begin{equation}
    s_{ij} = \vq_i^\top\vk_j+b_{ij}
    \qquad\text{(additive)}
    \qquad\text{or}\qquad
    s_{ij} = \vq_i^\top\mM_{ij}\vk_j
    \qquad\text{(multiplicative)}.
\end{equation}

The simplest choice is no position encoding at all, or \nope \citep{kazemnejad2023impact} having $b_{ij}=0$, or equivalently $\mM_{ij}=\mI$, so attention depends only on content.
The popular encoding \rope \citep{su2024roformer} sets $\mM_{ij}=\mR_i^\top\mR_j$,
where $\mR_i$ is a position-dependent rotation matrix. 
Other encodings such as \texttt{T5} \citep{raffel2020exploring} learns an additive bias $b_{ij}$ for each bucketed relative distance.
We now introduce decay-based position encodings.

\paragraph{Decays.}
A decay is a position encoding under which the influence of a key in attention decreases as it moves further away from the query.
An additive encoding with this property is an \textit{additive decay}, and a multiplicative encoding with this property is a \textit{multiplicative decay}.
Decays are parameterized by accumulating per-step terms from key position $j$ to query position $i$, with scalar biases $b_t\in\mathbb{R}$ in the additive case, or operators $\mM_t\in\mathbb{R}^{d\times d}$ in the multiplicative case:
\begin{equation}
b_{ij}:=b_{i} := \sum_{t=j+1}^{i} b_t,
\qquad
\mM_{ij} := \mM_{i} := \mM_i\mM_{i-1}\cdots\mM_{j+1},
\label{eq}
\end{equation}
where the product is ordered so that $\mM_{j+1}$ acts on the key first.
For $i=j$, the empty sum and product give $b_{i}=0$ and $\mM_{i}=\mI$.
Each additional step between the key and query introduces one more additive term or multiplicative factor.
Decays constrain these terms to be non-positive, $b_t\leq0$, in the additive case, and non-expansive, $|\mM_t|_2\leq1$ (all singular values at most $1$), in the multiplicative case, with at least some steps strictly decaying.

An additive decay suppresses a query--key pair as a whole.
The bias $b_{ij}$ ranges from $0$ (no decay) to $-\infty$ (the key is ignored).
One of the simplest additive decays is \alibi \citep{press2022train}, which uses a fixed $b_t=-\gamma$ with $\gamma>0$, giving $b_{ij}=-\gamma(i-j)$.
Each attention head applies a fixed, data-independent linear decay as the distance between $\vq_i$ and $\vk_j$ increases.
\fox \citep{lin2025forgetting} makes this decay data-dependent by predicting a nonnegative $\gamma_t$ from each token and setting $b_t=-\gamma_t$, giving $b_{ij}=-\sum_{t=j+1}^{i}\gamma_t$.
Unlike \alibi, the resulting decay depends on the contents of the tokens between the query and key.

A multiplicative decay shrinks individual features of the query--key interaction, such as channels or learned directions.
Each feature is scaled by a factor of magnitude at most $1$.
\wall \citep{pai2026wall} shrinks individual channels with $\mM_t=\operatorname{diag}(\boldsymbol{\alpha}_t)$, $\boldsymbol{\alpha}_t\in(0,1]^d$.
Each channel therefore accumulates its own data-dependent decay along the path from key $j$ to query $i$.
\pathpe \citep{yang2025path} shrinks one learned direction per step with a Householder-like transform $\mM_t=\mI-\beta_t\vw_t\vw_t^\top$, $\|\vw_t\|_2=1$, $\beta_t\in(0,2)$, predicted from token $t$.
In spirit, \wall plays a role analogous to a channel-wise multiplicative version of \fox, although the two methods modify the attention score differently: \fox adds a scalar penalty to the logit, whereas \wall rescales query--key interactions independently across channels.

The two decays are complementary: an additive decay can push a key down until it is ignored ($b_{ij}\to-\infty$), whereas a multiplicative decay can only shrink a feature's contribution to $s_{ij}$ to $0$, so even a fully decayed key keeps a non-zero attention weight (\Cref{sec:discussion}).
Multiplicative decay can thus neutralize individual features but never suppress the key, while additive decay can suppress the key but not individual features.
\par

\paragraph{Write-time versus read-time decay.}
In every decay above, the per-step terms $b_t$ and $\mM_t$ depend only on the
token at step $t$.
The decay between two positions is therefore decided at \textit{write time}, as the intervening tokens enter the cache, and every later query sees the same decay, whether it needs local context or a distant key. 
However, attention keeps every past key in the cache, meaning this decision could instead be made at \textit{read time}, by the query itself. 
In \Cref{sec:qdecay}, we introduce \qdecay, which does exactly this: each query scales the decay for its own past, from keeping it in full to removing it entirely.

%% file: sections/04-related-work.tex
\section{Related Work}
\label{sec:related_work}

\paragraph{Rotary position encodings.}
The most widely adopted position encoding is \rope \citep{su2024roformer}.
\rope rotates each query and key by an angle proportional to its absolute position, such that their dot product depends only on the relative distance between them.
However, \rope commonly overfits to relative distances seen during pretraining, resulting in poor length extrapolation
\citep{press2022train,barbero2025round,lin2025forgetting,yang2026rope}.
\paragraph{Decay-based position encodings.}
Decay-based encodings \citep{press2022train,lin2025forgetting,pai2026wall,yang2025path} alleviate extrapolation issues by down-weighting distant tokens, so that tokens beyond the training length are effectively ignored.
As discussed in \Cref{sec:positional-encoding}, all of them fix the decay at write time, so distant tokens are eventually forgotten regardless of their relevance. 
\qdecay instead lets each query control the decay at read time.

This write-time design of decay-based position encodings is inherited from forget gates in linear recurrences \citep{afzal2026legacy}.
Modern recurrent and state-space language models compress history into a fixed-size state, motivating increasingly expressive mechanisms for deciding what information to retain, transform, route, or decay as each token is processed
\citep{yang2024gated,afzal2026raven,lahoti2026mamba3}, and once information leaves the fixed-size state it cannot be recovered.
Attention has no such constraint, since it retains the full cache.
Consequently, \qdecay \textit{has no equivalent linear recurrence} \citep{afzal2026legacy}, since a recurrence cannot undo forgetting that has already been applied to its state.

\paragraph{Query- and Key-dependent position encodings.}
Several methods \citep{golovneva2024cope,zheng2024dape,opper2025tra} let the position encoding depend \emph{jointly} on both the query and the key. 
However, this joint dependence on each query--key pair makes them hard to implement efficiently.
For instance, \cite{golovneva2024cope,opper2025tra} accumulate a running count over the keys that must be carried across blocks of keys, which forces each query to process its keys sequentially and limits parallelism.
\citet{opper2025tra} describe a FlashAttention-style implementation of their method (\texttt{TRA}) as ``highly speculative'' and ``not trivial''.
As a result, these methods are trained only at short context lengths (say 128 tokens \citep{opper2025tra}) and small model sizes, questioning their ability to be deployed at frontier model sizes and long-contexts.

\qdecay conditions only on the query --- it predicts one scale per query per head and reuses it for all past keys, so each block of keys can apply it independently, which keeps \qdecay compatible with fast FlashAttention-style algorithm \citep{dao2022flashattention}.
In the appendix, we show that \qdecay implementation is as efficient as \rope with FlashAttention-3 (\texttt{FA3}) \citep{shah2024flashattention3} (\Cref{tab:training-kernels,fig:qdecay-inference-speed}).
As a result, \qdecay can be scaled to large model sizes and long context lengths (see \Cref{sec:extension}).
\par

The closest work to \qdecay is \texttt{CABLE} \citep{veisi2025cable}, which also lets each query rescale an additive decay: a per-query weight multiplies a learned cumulative bias.
The difference is what the rescaling can reach.
\qdecay is designed so that each query can choose between its decay and \nope, making the model a learned, per-query hybrid of the two, where existing \nope hybrids fix this choice per layer or head \citep{llama4,vasylenko2026long}.
\texttt{CABLE} instead only strengthens or weakens its decay: its \texttt{softplus} weight is strictly positive, so no query ever recovers \nope and the remaining decay keeps accumulating over long contexts.
\Cref{sec:why-qdecay-works} shows the importance of this choice.
On long-context RULER tasks, \qdecay outperforms \texttt{CABLE} (\Cref{app:cable}).
\par

\paragraph{No positional encoding.}
No position encoding (\nope) has been found to be an important tool for long-context recall \citep{yang2026rope}.
However, lacking recency bias, pure \nope fails to model language well \citep{haviv2022transformer} (see \Cref{tab:main-results}).
\qdecay interpolates between these behaviors: queries can retain recency bias if useful, while recovering \nope when long-range recall is required.

\paragraph{Retrieval in language models.}
Prior work has identified a small subset of transformer attention heads that play a disproportionate role in long-context retrieval
\citep{bick2025understanding,wu2025retrieval,zhang2025queryfocused}.
Hybrid models, which combine recurrent or state-space layers with attention layers, provide a natural way to exploit this concentration
\citep{glorioso2024zamba,lieber2024jamba}.
\citet{bick2025understanding} show that retrieval ability is concentrated in a small fraction of attention heads, and \citet{bick2026retrieval} show that retaining these heads while replacing the rest with recurrent layers preserves much of the Transformer's retrieval capability.
\citet{bick2026ark} find the same specialization in a hybrid that learns, per token, which keys to keep in softmax attention.
Retrieval is also among the hardest capabilities to recover when distilling Transformers into recurrent state-space models
\citep{bick2024transformers,wang2024mamba,bick2025llamba,paliotta2025thinking}.
\qdecay addresses the same retrieval challenge within attention itself, allowing each query to remove positional decay when distant information is relevant.

%% file: sections/03-method.tex
\section{\qdecay: Query-Dependent Decay}
\label{sec:qdecay}

\subsection{\qdecay controller}

\qdecay is a query-dependent controller placed on top of any decay-based additive
position encoding. It lets each query set the intensity of the underlying
decay at read time.
For an additive decay-based encoding with bias $b_{ij}$, \qdecay modifies the
attention logit between query $i$ and key $j$ to:
\begin{equation}
    s_{ij}
    =
    \vq_i^\top\vk_j
    +
    \widetilde{b}_{ij},
    \qquad
    \widetilde{b}_{ij}
    =
    \underbrace{b_{ij}}_{\text{any decay}}
    \cdot
    \underbrace{\delta_i}_{\text{``controller''}},
    \qquad
    \delta_i \geq 0,
\end{equation}

where the controller $\delta_i$ is predicted from the current token $\vx_i$\footnote{Strictly, $\delta_i$ depends on the hidden state $\vx_i$ of the current token rather than on the query vector $\vq_i$ itself. We call it \emph{query-dependent} because it is set by the token that is \emph{attending} to the past, i.e., the query position $i$}. 

Existing additive decays accumulate with distance, either by a fixed amount per step (\alibi, $b_{ij}=-\gamma(i-j)$) or by a data-dependent sum over the intervening tokens (\fox; \Cref{sec:background}).
The controller $\delta_i$ rescales how fast this decay grows for query $i$.

When $\delta_i\to0$, the underlying encoding is removed and the
query recovers \nope; $\delta_i=1$ leaves the encoding unchanged; and
$\delta_i>1$ increases the intensity of its decay.
Crucially, this choice is made afresh by every query: one query can let
the underlying decay forget the past ($\delta_{i}>0$), and the very next can undo that
forgetting by setting $\delta_{i+1}\to0$ and reading the past without any
decay (see \Cref{fig:qdecay-softmax-example} in \Cref{app:softmax-example} for an example).
Nothing is ever permanently forgotten unlike in \fox or \wall (see discussion in \Cref{sec:discussion}).
\qdecay thus \emph{learns when to forget}: it forgets when
that helps, while keeping every token recoverable for recall.

\subsection{\qdecay-\alibi}

\paragraph{Parameterization.}
For simplicity, we instantiate \qdecay with the additive
decay-based encoding, \alibi, whose per-head decay is just $b_{ij}=-(i-j)\gamma$ where $\gamma>0$. Now, attaching the \qdecay controller gives:
\begin{equation}
\begin{aligned}
    \widetilde{b}_{ij}
    &=
    \underbrace{-(i-j)\gamma}_{\text{\alibi base decay}}
    \cdot
    \underbrace{\delta_i}_{\text{``controller''}}
    =
    -(i-j)\alpha_i, \\
    \text{where}\qquad\alpha_i &= \gamma\delta_i,
    \qquad
    \delta_i=
    \operatorname{ReLU}\!\left(\vw^\top \vx_i + c\right).
\end{aligned}
\end{equation}
For simplicity, we fold the decay $\gamma$ and the controller $\delta_i$
into a single quantity $\alpha_i=\gamma\delta_i$, the \emph{effective}
query-dependent decay for \qdecay-\alibi: a large $\alpha_i$ favors nearby
keys, while $\alpha_i=0$ removes the underlying \alibi decay and recovers
\nope for query $i$.
\Cref{fig:bias-matrices-heatmap} illustrates how the controller rescales each
row of the additive bias.
The controller parameters $\vw$ and $c$ are learned separately for each head.

\paragraph{Initialization.}
We set $\gamma=e^A$ and initialize $\gamma$ to geometrically spaced values
from $1/2$ to $1/128$ across heads.
This initialization is inspired by Mamba-2 \citep{dao2024transformers}.
Moving slightly away from traditional \alibi, we make the scalar $A$ learnable in \qdecay-\alibi. Further, we set the \qdecay controller parameters $\vw=\boldsymbol{0}$ and $c=1$, giving $\delta_i=1$ for every query at initialization.
Thus, each head starts with the \alibi slope $\gamma$ and can learn when to retain decay or move towards \nope.
Other initializations did not result in better performance (\Cref{app:qdecay_init_ablation}).

\paragraph{Training.}
We predict all query-dependent decays in parallel with a linear projection, adding $O(ND)$ work for a sequence of length $N$ and hidden dimension $D$.
We implement the bias as a \texttt{FlexAttention} score modifier, which evaluates $b_{ij}$ tile by tile and avoids materializing an $N\times N$ bias matrix.
\qdecay-\alibi adds minimal parameters per layer: a linear projection and one learned scalar per head, requiring just $O(D)$ additional parameters ($\leq 0.1\%$).

We explore applying the \qdecay controller to other additive decays in \Cref{app:qdecay_fox}.%

%% file: sections/05-experiments.tex
\section{Experiments}
\label{sec:experiments}
We provide a high-level overview of our experiments.
We evaluate \qdecay on synthetic recall (\Cref{sec:toy}), short-context language modeling (\Cref{sec:lm}), long-context recall, extrapolation, and long-document tasks (\Cref{sec:recall-experiments,sec:extrapolation,sec:longbench}), and in three practical settings: as a drop-in replacement for \rope, under long-context extension, and alongside multiplicative encodings (\Cref{sec:drop-in,sec:extension,sec:complementary}).

\paragraph{Setup.} Unless stated otherwise, we pretrain transformers at two scales: 250M parameters on
10B tokens (\texttt{24L12H768D}) and 800M parameters on 30B tokens
(\texttt{24L16H1536D}), following \citet{afzal2026raven}.

\begin{wrapfigure}[16]{r}{0.46\linewidth}
    \vspace{-\intextsep}
    \centering
    \includegraphics[width=\linewidth]{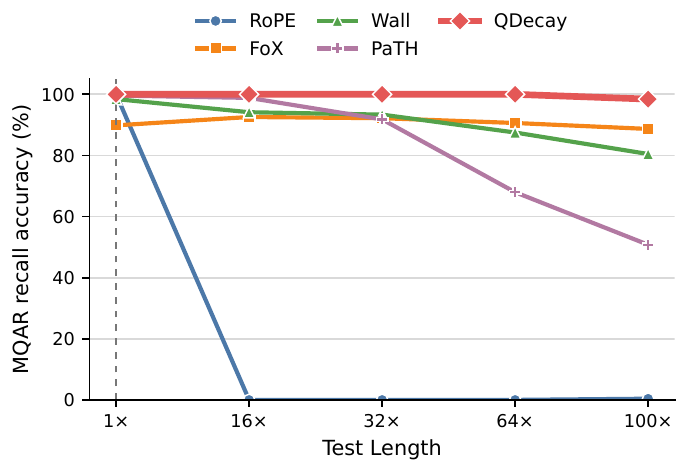}
    \caption{
    \textbf{MQAR recall.}
    Existing encodings fail to recall beyond the training length,
    even on a simple recall task. \qdecay retains near-perfect performance
    up to $100\times$ the training length.}
    \label{fig:mqar-length-extrapolation}
\end{wrapfigure}
All models are trained on FineWeb-Edu \citep{penedo2024fineweb} with the
Llama-2 tokenizer and a 4K context length, using a batch size of 0.5M
tokens, 1B tokens of warmup, and cosine decay from a peak learning rate
of $8\times10^{-4}$ (250M) and $4\times10^{-4}$ (800M).

Unless stated otherwise, we use \qdecay-\alibi throughout and refer to it simply as \qdecay.

We compare \qdecay with \textit{additive} encodings (\fox \citep{lin2025forgetting}, \alibi \citep{press2022train}) and \textit{multiplicative} encodings (\rope \citep{su2024roformer}, \wall \citep{pai2026wall}, \pathpe \citep{yang2025path}).
Training and evaluation details are in \Cref{app:training,app:evaluation}; per-task results are in \Cref{app:detailed-results}.

\subsection{Synthetic Experiment}
\label{sec:toy}
\suppressfloats[t]%

\Cref{fig:mqar-length-extrapolation} tests recall on the multi-query associative recall (MQAR) task
\citep{arora2024zoology}, where the model must recall the values of
queried keys from context. 
We train on 128-token sequences with 8 single-token key--value pairs among filler tokens, and test on sequences up to $100\times$ longer. 
We grid search the best learning rate for all methods.

\subsection{Language Modeling}
\label{sec:lm}

\begin{figure}[t]
    \centering
    \includegraphics[width=\linewidth]{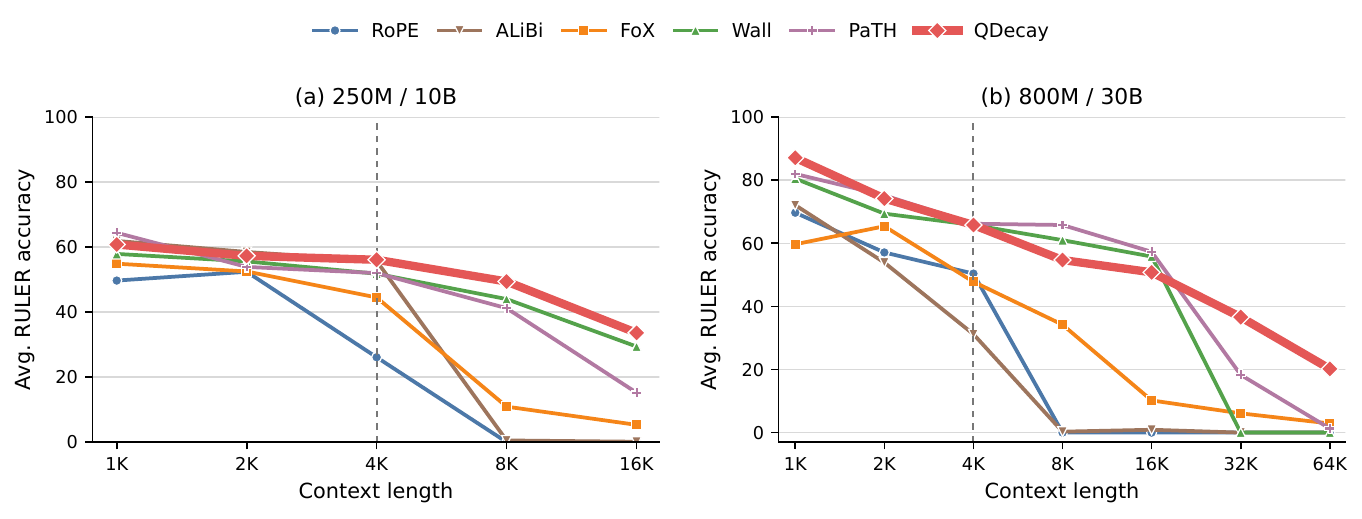}
    \caption{
    \textbf{Long-context recall.}
    Average RULER accuracy (across seven tasks) for 250M models up to 16K
    (left) and 800M models up to 64K (right); all models are pretrained at
    4K (dashed line). \qdecay is the only encoding that retains recall at
    $8$--$16\times$ the pretraining length.
    }
    \label{fig:ruler-recall}
\end{figure}

\begin{wraptable}[18]{r}{0.36\linewidth}
    \vspace{-\intextsep}
    \centering
    \setlength{\tabcolsep}{5pt}
    \footnotesize
    \begin{tabular}{lccc}
        \toprule
        Model & LM ppl. $\downarrow$ & LM eval. $\uparrow$ & Recall $\uparrow$ \\
        \midrule
        \multicolumn{4}{l}{\textit{250M/10B}} \\
        \rope   & 36.7 & 42.0 & 32.8 \\
        \alibi  & \underline{29.2} & 42.9 & 40.5 \\
        \fox    & 30.8 & \underline{43.0} & 35.0 \\
        \wall   & 33.6 & 42.2 & \textbf{42.9} \\
        \pathpe & 29.6 & 42.3 & 42.2 \\
        \nope   & 59.5 & 39.2 & 22.5 \\
        \rowcolor{red!8}
        \qdecay & \textbf{29.1} & \textbf{43.2} & \underline{42.8} \\
        \midrule
        \multicolumn{4}{l}{\textit{800M/30B}} \\
        \rope   & 18.0 & 49.5 & 54.1 \\
        \alibi  & \underline{16.4} & \underline{50.8} & \textbf{57.5} \\
        \fox    & \textbf{16.2} & \textbf{51.1} & 51.3 \\
        \wall   & 17.2 & 49.4 & 55.6 \\
        \pathpe & 16.6 & 50.6 & 56.3 \\
        \nope   & 19.6 & 48.1 & 55.1 \\
        \rowcolor{red!8}
        \qdecay & \textbf{16.2} & 50.5 & \underline{56.6} \\
        \bottomrule
    \end{tabular}
    \caption{
    \textbf{Language modeling.}
    Language-modeling perplexity, evaluation accuracy, and
    real-world recall, each averaged across tasks. Details in
    \Cref{app:evaluation}.
    }
    \label{tab:main-results}
\end{wraptable}

We report averages across short-context language-modeling and recall tasks
in \Cref{tab:main-results}.

\textbf{\qdecay is on-par or better at short context.}
\qdecay is competitive with existing encodings on standard short-context language
modeling and real-world recall tasks up to 2K tokens, even outperforming the popular \rope in these settings.
In contrast, always-on \nope performs worse on all three
short-context aggregates. 
\qdecay can recover \nope for individual queries
without discarding a useful recency bias everywhere.

\subsection{Long-context Recall}
\label{sec:recall-experiments}

We evaluate long-context recall on RULER \citep{hsieh2024ruler}, using
seven tasks that span single-needle (\texttt{S-NIAH-1,2,3}) and
multi-needle (\texttt{MK1, MK2, MQ, MV}) settings, and report accuracy averaged
across tasks.
We evaluate from within the 4K pretraining length up to
16K for 250M models and 64K for 800M models.
\Cref{fig:ruler-recall} reports the 250M (left) and 800M (right) results.

\textbf{\qdecay achieves the best recall at extreme extrapolation.}
At 32K and 64K, $8$--$16\times$ the pretraining length, \qdecay has the best recall performance while other encodings collapse to near zero (\Cref{fig:ruler-recall}).
These gains do not come at the cost of recall within 4K, where \qdecay
matches or exceeds existing encodings.

We note that while the data-dependent multiplicative encodings \wall and \pathpe do perform better on average at RULER 8-16K context length at 800M scale, they both impose significant additional overhead: they are substantially slower to train than the others (\Cref{sec:training_speed}), and in the case of \wall, add a non-negligible amount of model parameters and FLOPs.

\subsection{Long-context Extrapolation}
\label{sec:extrapolation}

Following \citet{lin2025forgetting}, we evaluate the 800M models on long books
(\texttt{pg19} \citep{rae2019compressive}) and report cumulative log perplexity, the
average loss over the first $L$ tokens, for $L$ from 0.5K to 64K.
\Cref{fig:pg19-log-ppl} shows the results from 2K onward.
Since the models are pretrained at
4K, this measures extrapolation up to $16\times$ the pretraining length.

\textbf{\qdecay is the only encoding that extrapolates to 64K.}
The perplexity of \qdecay remains stable through 64K, while every other
encoding degrades, \rope immediately beyond 4K and \fox, \wall, and
\pathpe at longer lengths.
Importantly, \textbf{\qdecay extrapolates without sacrificing recall.}
\Cref{sec:recall-experiments} shows \qdecay
retains recall at 64K, where other encodings collapse. 
We discuss why
existing encodings fail in \Cref{sec:discussion}.
Rescaling \rope's frequencies with YaRN \citep{peng2024yarn} at inference time prevents divergence, but its perplexity is still significantly worse (\Cref{app:yarn}).

\needspace{5\baselineskip}%
\subsection{\texorpdfstring{Long-document Tasks}{Long-document Tasks}}
\label{sec:longbench}

We evaluate the 800M models on real long-document tasks from LongBench
\citep{bai2024longbench}: single-document QA, multi-document QA, and
summarization. We group examples by context length and report F1 for QA and
ROUGE-L for summarization (\Cref{tab:longbench}). Per-dataset results are in
\Cref{app:longbench}.

\textbf{\qdecay performs strongly beyond the pretraining length.}
Beyond 4K, \qdecay outperforms all encodings in 8 of the 9 settings.
Within 4K, it is the best or within 0.8 points of the best.
\par

\begin{table}[!b]
    \vspace{-0.75\baselineskip}
    \centering
    \captionsetup{skip=3pt}
    \renewcommand{\arraystretch}{0.90}
    \setlength{\tabcolsep}{9pt}
    \caption{%
    \textbf{Long-document tasks.}
    LongBench results for the 800M models, grouped by context length.
    Each group is the average over its tasks.}
    \label{tab:longbench}
    \footnotesize
    \begin{tabular}{lcccc|cccc|cccc}
        \toprule
        & \multicolumn{4}{c}{Single-doc QA (F1 $\uparrow$)}
        & \multicolumn{4}{c}{Multi-doc QA (F1 $\uparrow$)}
        & \multicolumn{4}{c}{Summarization (ROUGE-L $\uparrow$)} \\
        \cmidrule(lr){2-5}
        \cmidrule(lr){6-9}
        \cmidrule(lr){10-13}
        Model
            & 0--4K & 4--8K & 8--16K & 16K+
            & 0--4K & 4--8K & 8--16K & 16K+
            & 0--4K & 4--8K & 8--16K & 16K+ \\
        \midrule
        \rope
            & 6.7 & 2.2 & 2.5 & 2.0
            & 8.8 & 0.7 & 0.8 & 0.3
            & 9.5 & 4.5 & 4.5 & 5.1 \\
        \alibi
            & \textbf{13.6} & 5.2 & 4.4 & 4.6
            & \textbf{12.0} & 4.7 & 3.6 & 2.2
            & 9.6 & 7.6 & 6.8 & 7.7 \\
        \fox
            & 13.5 & 8.5 & 6.7 & 6.9
            & 10.9 & 7.9 & 4.4 & 3.5
            & 6.6 & 10.0 & 6.6 & 7.0 \\
        \wall
            & 9.5 & 6.8 & 6.8 & 7.9
            & 10.3 & 3.7 & 2.4 & 2.1
            & 9.2 & \textbf{12.0} & 10.4 & 10.5 \\
        \pathpe
            & 11.2 & 6.9 & 7.3 & 8.1
            & 11.4 & 7.1 & 5.6 & 3.7
            & 9.3 & 8.3 & 7.4 & 9.6 \\
        \rowcolor{red!8}
        \qdecay
            & 13.4 & \textbf{9.0} & \textbf{9.7} & \textbf{12.5}
            & 11.2 & \textbf{9.6} & \textbf{5.8} & \textbf{5.4}
            & \textbf{11.0} & 11.7 & \textbf{11.2} & \textbf{11.2} \\
        \bottomrule
    \end{tabular}
\end{table}

\subsection{\qdecay is a Drop-in Replacement}
\label{sec:drop-in}

Many recent models interleave sliding-window and full-attention layers for memory-efficient long-context inference \citep{agarwal2025gpt,llama4,cohere2025commanda}.
To test whether \qdecay is a drop-in encoding for such practically deployed
configurations, we train hybrids with three 2K sliding-window layers per
full-attention layer (\texttt{3:1} ratio) and compare the standard
\rope (SWA) + \nope (Full) recipe \citep{llama4,yang2026rope} against simply using \qdecay
for both the sliding-window and full-attention layers.

\begin{table}[h]
        \centering
    \begin{minipage}[t]{0.63\linewidth}
    \caption{
    \textbf{\qdecay is a drop-in replacement.}
    800M/30B models. Hybrids use a $3{:}1$ mixture of 2K sliding-window and full-attention layers.}
    \label{tab:drop-in-replacement}
    \end{minipage}\hfill
    \begin{minipage}[t]{0.33\linewidth}
    \caption{
    \textbf{128K extension.}
    800M models fine-tuned on 128K \texttt{pg19} sequences.}
    \label{tab:long-context-extension}
    \end{minipage}

    \vspace{-0.5\baselineskip}
    \begin{minipage}[t]{0.63\linewidth}
    \centering
    \setlength{\tabcolsep}{3.5pt}
    \renewcommand{\arraystretch}{1.13}%
    \footnotesize
    \begin{tabular*}{\linewidth}{@{\extracolsep{\fill}}lccc|ccc!{\color{gray!60}\vrule width \arrayrulewidth}cc@{}}
        \toprule
        & \multicolumn{3}{c}{Language modeling}
        & \multicolumn{5}{c}{RULER (avg.\ across tasks)} \\
        \cmidrule(lr){2-4}
        \cmidrule(l){5-9}
        Model & LM ppl. $\downarrow$ & LM eval. $\uparrow$ & Recall $\uparrow$
            & 1K & 2K & 4K & 8K & 16K \\
        \midrule
        \multicolumn{9}{@{}l}{\textit{Full attention}} \\
        \rope
            & 18.0 & 49.5 & 54.1
            & 69.7 & 57.1 & 50.4 & 0.0 & 0.0 \\
        \rowcolor{red!8}
        \qdecay
            & \textbf{16.2} & \textbf{50.5} & \textbf{56.6}
            & \textbf{87.1} & \textbf{74.2} & \textbf{65.8}
            & \textbf{54.7} & \textbf{50.8} \\
        \multicolumn{9}{@{}l}{\textit{Full + sliding-window attention}} \\
        \rope (SWA) + \nope (Full)
            & 18.5 & 50.0 & 41.0
            & 75.7 & \textbf{73.3} & 33.9 & 19.0 & 11.7 \\
        \rowcolor{red!8}
        \qdecay (SWA + Full)
            & \textbf{16.2} & \textbf{51.5} & \textbf{50.7}
            & \textbf{77.7} & 72.6 & \textbf{62.7}
            & \textbf{47.7} & \textbf{32.6} \\
        \bottomrule
    \end{tabular*}
    \end{minipage}\hfill
    \begin{minipage}[t]{0.33\linewidth}
    \centering
    \setlength{\tabcolsep}{8.5pt}
    \footnotesize
    \begin{tabular}{lcc}
        \toprule
        & \texttt{pg19} & RULER \\
        \cmidrule(lr){2-2}
        \cmidrule(l){3-3}
        Model & PPL $\downarrow$ & S-NIAH $\uparrow$ \\
        \midrule
        \rope ($\theta{=}1$M) & 12.9 & 14.7 \\
        \rope (YaRN) & 12.9 & 20.0 \\
        \alibi & 13.4 & 2.7 \\
        \fox & 12.0 & 21.3 \\
        \wall & 20.9 & 10.7 \\
        \pathpe & 12.5 & 10.7 \\
        \rowcolor{red!8}
        \qdecay & \textbf{11.9} & \textbf{52.0} \\
        \bottomrule
    \end{tabular}
    \end{minipage}
\end{table}

The all-\qdecay hybrid outperforms the \rope--\nope hybrid on standard language
modeling, real-world recall, and long-context RULER (\Cref{tab:drop-in-replacement}).
As a result, rather than deciding where to
place \qdecay in a SWA + Full attention hybrid, one can simply use \qdecay in every layer and get improvements across language modeling and recall.

\subsection{Long-context Extension}
\label{sec:extension}

In practice, models are pretrained at short context and then extended to long context with a short fine-tuning stage.
To test whether \qdecay also helps in this setting, we start from the 800M checkpoints, pretrained at 4K,
and perform a small long-context extension phase: we fine-tune \rope, \alibi, \fox,
\wall, \pathpe, and \qdecay on 128K-token sequences from \texttt{pg19}
\citep{rae2019compressive} for 100 steps (${\sim}$105M tokens).
For \rope, we extend with two standard recipes: a larger base frequency
and YaRN \citep{peng2024yarn}.
We grid searched the \rope base frequency and selected $\theta=1$M, which gave the lowest
128K \texttt{pg19} perplexity (\Cref{tab:rope-base-sweep}).
We then evaluate on the RULER single-needle tasks (\texttt{S-NIAH-1,2,3}) at 128K.
Details are in \Cref{app:extension}; per-task results are in \Cref{tab:long-context-extension-full}.

\textbf{\qdecay extends to 128K most effectively.}
\qdecay more than doubles the average RULER accuracy of the best \rope configuration
(\Cref{tab:long-context-extension}).

Note that even after fine-tuning on 128K-token sequences, \wall has the highest \texttt{pg19} perplexity at that length.
One possible explanation is that accumulated decay pushes the logits of old keys toward zero,
spreading attention nearly uniformly across those keys (see \Cref{sec:discussion} and \Cref{app:wall-collapse}).

\subsection{\texorpdfstring{\qdecay Helps Multiplicative Encodings Extrapolate}{QDecay Helps Multiplicative Encodings Extrapolate}}
\label{sec:complementary}

To test whether the additive \qdecay can complement multiplicative encodings, we construct two hybrids: beginning with a multiplicative encoding (\wall or \pathpe) layer followed by \qdecay, interleaved throughout.
Adding \qdecay improves both multiplicative encodings on long-context recall
and extrapolation, with the hybrids degrading more gracefully beyond the
pretraining length than \wall or \pathpe alone
(\Cref{tab:multiplicative-complementarity,fig:multiplicative-hybrids}, \Cref{app:complementary}).

\section{Understanding \qdecay}
\label{sec:why-qdecay-works}

\begin{wrapfigure}{R}{0.32\linewidth}
    \vspace{-0.75\baselineskip}
    \centering
    \includegraphics[width=\linewidth]{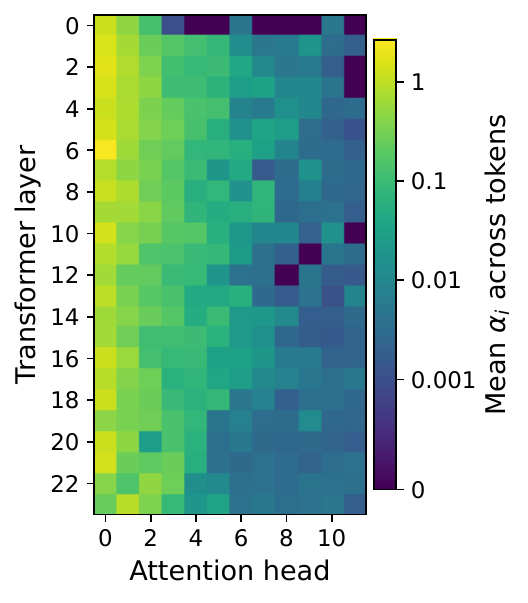}
    \captionsetup{skip=3pt}
    \caption{
    Mean effective decay $\alpha_i$ per layer and head across tokens in the 250M \qdecay
    model. 
    \nope (indicated by darker cells) emerges in the \textbf{first layer}, contrary to current \nope-\rope hybrid designs \citep{llama4}.
    More results and details in \Cref{app:qdecay-alpha-heatmaps}.
    }
    \label{fig:qdecay-alpha-250m}
    \vspace{-2\baselineskip}%
\end{wrapfigure}
\paragraph{``Turning off'' the underlying decay is the main driver for recall.}
The flexibility to switch to \nope helps \qdecay recall information from far back in the context.
To test this, we keep the \texttt{ReLU} controller and add a floor to the effective
decay, $\alpha_i=\gamma\delta_i+\epsilon$.
For $\epsilon>0$, no query can turn off the decay entirely.
Average RULER recall drops as the floor $\epsilon$ increases, i.e., as the ability
to reach pure \nope is restricted (\Cref{app:not_letting_heads_go_nope}).

Further, \qdecay uses a \texttt{ReLU} for the controller (\Cref{sec:qdecay}), so $\alpha_i$ can be exactly $0$ (pure \nope).
A \texttt{softplus} only approaches zero, and performs worse, especially on recall beyond the 4K pretraining length (\Cref{app:qdecay_softplus_ablation}).
The same problem possibly plagues \fox, whose strictly positive \texttt{softplus}
decay can never fully recover \nope (\Cref{sec:discussion}), and replacing it
with a \texttt{ReLU} improves \fox's recall (\Cref{app:fox_relu}).

\paragraph{\qdecay chooses its own hybrid}
\nope is important for recall \citep{yang2026rope} and indeed many large
open-source models interleave \nope layers with a relative encoding such as
\rope with sliding-window
\citep{yang2026rope,cohere2025commanda,llama4,agarwal2025gpt}.
However, the optimal placement of \nope, \rope, and sliding-windows is
unclear and relies on heuristics, despite recall being highly
sensitive to these choices \citep{prakash2026shortwindows,cabannes2026short}.
\qdecay instead lets training and the current context decide where to turn off the decay, per token, rather than hand-engineering it.
The same holds for sliding windows: a query with large decay $\alpha_i$ attends only to recent tokens and acts as a sliding-window whose width it picks itself.
The learned configuration in \qdecay differs from existing hybrids.
Interestingly, \Cref{fig:qdecay-alpha-250m} shows that \nope emerges
in the first layer in \qdecay, whereas hybrids typically place \nope layers at fixed intervals after several \rope layers. 
The same pattern appears at 800M. 
See \Cref{app:qdecay-alpha-heatmaps} for discussion regarding the general left-to-right color gradient pattern we observe in \Cref{fig:qdecay-alpha-250m}.
Comparisons with other hand-designed hybrids from the literature are in \Cref{app:hybrid-baselines}.

\paragraph{\qdecay has dynamic decay depending on the context}
\label{sec:alpha-dynamic}
The trained \qdecay model uses the flexibility of the decay $\alpha_i$ to change position encodings depending on the content.
In the vast majority of heads of the 250M model (265 of 288), $\alpha_i$ is exactly zero for some tokens and positive for others.
Further, nearly all heads (287 of 288) have a nonzero variance of $\alpha_i$ across tokens.
For a few heads, this variation is substantial across tokens.
\Cref{app:qdecay-alpha-heatmaps} reports variance of the decay across all heads in the 250M model.

\begin{figure}[H]
    \centering
    \resizebox{\linewidth}{!}{%
        \includegraphics[trim=0 0 558.54bp 0,clip]{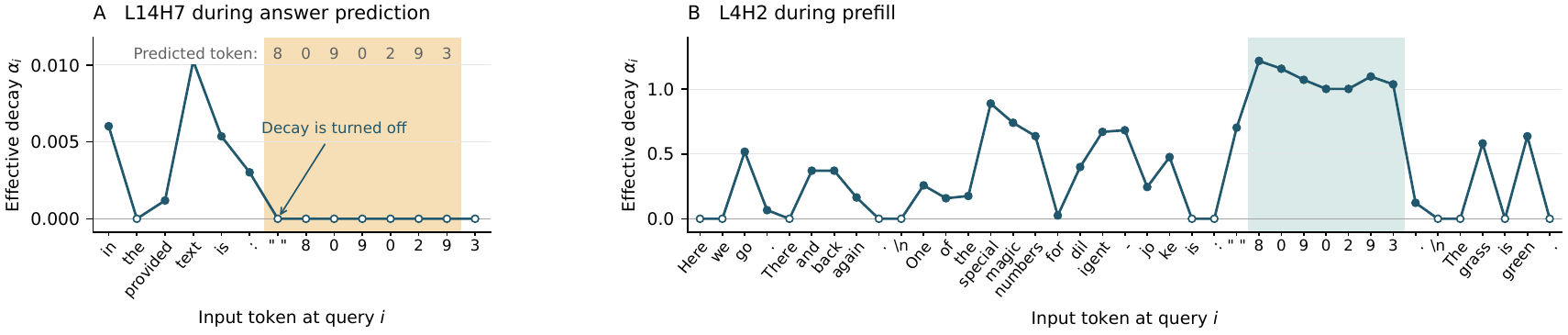}%
        \includegraphics[trim=320bp 0 0 0,clip]{figures/qdecay_alpha_prefill_answer.pdf}%
    }
    \caption{
    \textbf{\qdecay applies a strong decay while reading the needle and turns the decay off while retrieving it.}
    Per-token effective decay $\alpha_i$ for two heads of the 250M model on a RULER single-needle prompt.
    \textbf{(A)} Head \texttt{L14H7} during answer prediction.
    The predicted token is shown above each shaded position.
    The decay changes dynamically within this head: it is positive on some prompt tokens
    but drops to exactly zero at every position that predicts a digit of the needle.
    At the space token where the model predicts the first answer digit (\texttt{8}),
    this head strongly attends to the passkey digits in the prompt (${\sim}85\%$ of its attention mass).
    \textbf{(B)} Head \texttt{L4H2} during prefill.
    The decay is strongest on the digits of the needle (shaded).}
    \label{fig:alpha-prefill-answer}
\end{figure}

\Cref{fig:alpha-prefill-answer} illustrates this behavior for two heads of the 250M model on a RULER single-needle prompt.
During prefill, an early-layer head applies its strongest decay when the model reads the digits of the needle (panel B).
While the model predicts the answer, a later-layer head sets $\alpha_i$ to exactly zero at every position that predicts a digit, so this head does not penalize the needle for its distance (panel A).

Further, this query dependence is essential:
replacing the query-dependent $\alpha_i$ with a query-independent scalar decay per head (``learnt \alibi'') hurts recall on long sequences (\Cref{sec:ablating-query-dependence}).

%% file: sections/08-future-work.tex
\section{Discussion \& Future Work}
\label{sec:discussion}

\paragraph{Failure modes of existing encodings.}
\alibi and \fox accumulate decay with distance, so the logit of an old key is driven toward $-\infty$ and the key is eventually forgotten.
This forgetting is what allows them to extrapolate: their \texttt{pg19} perplexity degrades gracefully rather than diverging (\Cref{fig:pg19-log-ppl}).
However, the same forgetting is fatal for recall: RULER accuracy falls off beyond the pretraining length (\Cref{fig:ruler-recall}).
Their parameterization compounds this problem: each $\gamma_t$ is strictly positive and can only approach zero, so some decay always accumulates over a sufficiently long sequence and the model can never fully recover \nope, which recall requires.
Indeed, allowing the decay to reach exactly zero substantially improves \fox's recall (\Cref{app:fox_relu}).

Multiplicative decays fail differently.
\wall applies an accumulated channel-wise decay
$\mM_{ij}=\operatorname{diag}\big(\bigodot_{t=j+1}^{i}\boldsymbol{\alpha}_t\big)$,
with $\boldsymbol{\alpha}_t\in(0,1]^d$, so the logit
$\vq_i^\top\mM_{ij}\vk_j$ shrinks toward $0$ rather than $-\infty$.
Old keys are therefore not discarded, but instead converge toward similar nonzero attention weights.
As a result, the correct key is drowned in a growing mass of stale keys.
This breaks both recall and extrapolation, which is why \wall collapses on both far beyond the pretraining length (\Cref{fig:ruler-recall,fig:pg19-log-ppl}).
In fact, \Cref{app:wall-collapse} confirms this empirically. At long contexts, attention logits for old keys in \wall decay toward zero, resulting in the loss of recall and ultimately, language modeling.
A similar argument may apply to \pathpe, whose accumulated Householder factors are contractive rather than channel-wise decays.
This contraction acts more slowly than additive decay, consistent with \pathpe retaining performance longer before eventually collapsing (\Cref{fig:ruler-recall,fig:pg19-log-ppl}).

\paragraph{Write-time versus read-time encodings.}
More generally, \fox, \wall, and \pathpe are all \emph{write-time} encodings: the position encoding or the transformation between key $j$ and query $i$ is determined by the intervening tokens $t\in(j,i]$.
Past tokens thus determine how every future query sees the past, and no future query can undo the forgetting (additive) or contraction (multiplicative) that has already accumulated.
\qdecay instead provides \emph{read-time} control over an additive encoding (\alibi in this work): each query $i$ can independently change how strongly the past is decayed (\Cref{sec:qdecay}).

\paragraph{Future Work.}
Additive and multiplicative encodings have complementary strengths.
Additive decay provides true forgetting, with logits driven to $-\infty$,
which is what makes extrapolation safe.
Multiplicative encodings such as \wall and \pathpe provide data-dependent,
direction-wise transformations of the keys that a scalar additive bias
cannot express.
Extending the read-time control of the \qdecay controller to multiplicative encodings such as \pathpe \citep{yang2025path} or \wall \citep{pai2026wall} is interesting future work.
We conduct a preliminary experiment applying \qdecay to a scalar variant of \wall (\Cref{app:qdecay-wall}).

\section{Conclusion}
We introduced \qdecay, a lightweight query-dependent controller that can attach to any additive decay-based position encoding and allows
each query to set the intensity of the underlying encoding.
Instantiated with \alibi, \qdecay-\alibi achieves the highest average RULER performance among
the tested encodings at 32K and 64K tokens (8--16$\times$ the pretraining length),
and its \texttt{pg19} perplexity remains stable through 64K.
Further, \qdecay-\alibi matches or improves upon existing encodings at short context and outperforms \rope, the de facto standard, on language modeling, extrapolation and long-context recall.
\qdecay-\alibi adds negligible parameters, is compatible with a fast FlashAttention-style algorithm and can readily serve as a drop-in replacement in attention-based models.

%% file: sections/06-ablations.tex
\section*{Appendix Contents}
\startcontents[appendix]
\printcontents[appendix]{}{1}{\setcounter{tocdepth}{2}\setlength{\parskip}{0pt}}
\clearpage
\section{Ablations}

\subsection{Ablating query dependence}
\label{sec:ablating-query-dependence}

To isolate the effect of query dependence, we compare \qdecay with a
query-independent variant at the 250M scale that learns one fixed decay rate per attention head.
This variant is equivalent to \alibi with learned slopes, whereas
\qdecay predicts a separate decay rate for each query.

\begin{table}[!htb]
    \centering
    \begin{minipage}[t]{0.65\linewidth}
    \caption{Comparison of query-independent learned \alibi slopes and
    query-dependent \qdecay. Recall averages SWDE, FDA, and SQuAD, while
    RULER scores are averaged across tasks.}
    \label{tab:qdecay-query-dependence}
    \end{minipage}\hfill
    \begin{minipage}[t]{0.31\linewidth}
    \caption{Validation perplexity for different \qdecay initializations (\Cref{app:qdecay_init_ablation}).}
    \label{tab:qdecay-init-ablation}
    \end{minipage}

    \vspace{-0.5\baselineskip}
    \begin{minipage}[t]{0.65\linewidth}
    \footnotesize
    \begin{tabularx}{\linewidth}[t]{@{}lYYYYY@{}}
        \toprule
        Model & LM ppl. $\downarrow$ & Recall $\uparrow$
            & RULER 4K & RULER 8K & RULER 16K \\
        \midrule
        Learned \alibi & 30.7 & 39.6 & 57.0 & 2.7 & 1.1 \\
        \qdecay & 29.1 & 42.8 & 56.1 & 49.4 & 33.6 \\
        \bottomrule
    \end{tabularx}
    \end{minipage}\hfill
    \begin{minipage}[t]{0.31\linewidth}
    \footnotesize
    \begin{tabularx}{\linewidth}[t]{@{}lY@{}}
        \toprule
        Initialization of $e^A$ & Val. PPL $\downarrow$ \\
        \midrule
        Geometric, $1/2$ to $1/128$ & 11.29 \\
        Uniform, $1/16$ & 11.39 \\
        \bottomrule
    \end{tabularx}
    \end{minipage}
\end{table}

\qdecay improves aggregate language-modeling perplexity and short-context
recall. The two models are comparable on RULER at 4K, but the query-independent
variant collapses at longer contexts.

\subsection{\qdecay initialization}
\label{app:qdecay_init_ablation}

We compare two initializations of the per-head decay scale $e^A$ while holding the
\texttt{ReLU} parameterization and all other training choices fixed.
Our default initializes the scales geometrically from $1/2$ to $1/128$ across heads;
the alternative initializes every head at $1/16$.

The uniform initialization does not improve validation perplexity over the
log-spaced initialization.

\subsection{\qdecay parameterization}
\label{app:qdecay_softplus_ablation}

We consider two ways to parameterize the query-dependent multiplier:
$\delta_i=\operatorname{softplus}(\vw^\top\vx_i+c)$ and
$\delta_i=\operatorname{ReLU}(\vw^\top\vx_i+c)$.
\texttt{Softplus} is strictly positive for finite inputs, so a query can only approach
\nope asymptotically, whereas \texttt{ReLU} can output exactly zero and hence
realize pure \nope for an individual query.

\begin{table}[!htb]
    \centering
    \caption{Comparison of the \texttt{Softplus} and \texttt{ReLU} parameterizations.
    Recall averages SWDE, FDA, and SQuAD, while RULER scores are averaged across tasks.}
    \label{tab:qdecay-softplus-relu}
    \small
    \setlength{\tabcolsep}{5pt}
    \begin{tabular}{lrrrrrr}
        \toprule
        Model & LM ppl. $\downarrow$ & LM eval. $\uparrow$ & Recall $\uparrow$
            & RULER 4K & RULER 8K & RULER 16K \\
        \midrule
        \qdecay (\texttt{Softplus}) & 28.2 & 43.0 & 43.7 & 48.0 & 35.2 & 15.3 \\
        \qdecay (\texttt{ReLU}) & 29.1 & 43.2 & 42.8 & 56.1 & 49.4 & 33.6 \\
        \bottomrule
    \end{tabular}
\end{table}

The two parameterizations perform essentially the same on the short-context recall tasks ($\sim 2$K tokens)
SWDE, FDA, and SQuAD.
In contrast, \texttt{ReLU} improves average RULER accuracy by $8.1$, $14.2$, and $18.3$
points at 4K, 8K, and 16K, respectively.

\subsection{Preventing heads from reaching \nope}
\label{app:not_letting_heads_go_nope}

\begin{figure}[!htb]
    \centering
    \begin{minipage}[t]{0.48\linewidth}
        \centering
        \includegraphics[width=\linewidth]{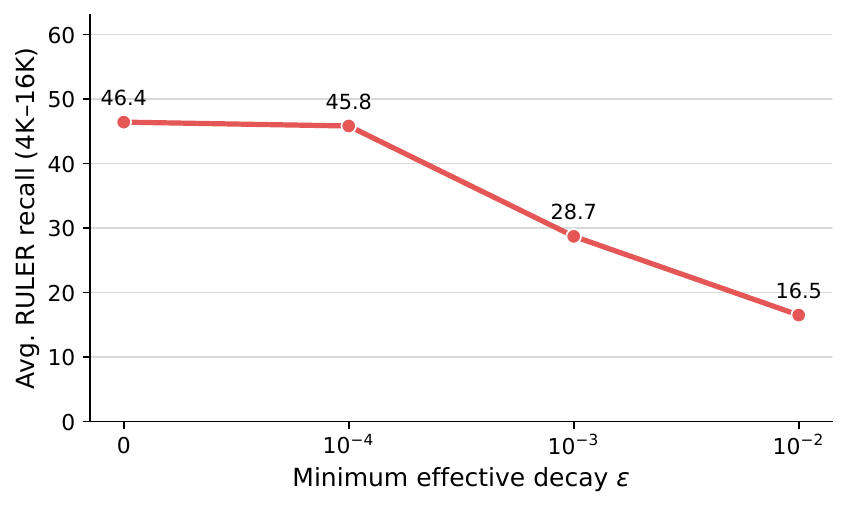}
        \caption{Average RULER recall as the minimum effective decay $\epsilon$
        increases. Each point averages accuracy across RULER tasks at 4K, 8K,
        and 16K. All four runs use the same \texttt{ReLU} parameterization.}
        \label{fig:qdecay-floor-ablation}
    \end{minipage}\hfill
    \begin{minipage}[t]{0.48\linewidth}
        \centering
        \includegraphics[width=\linewidth]{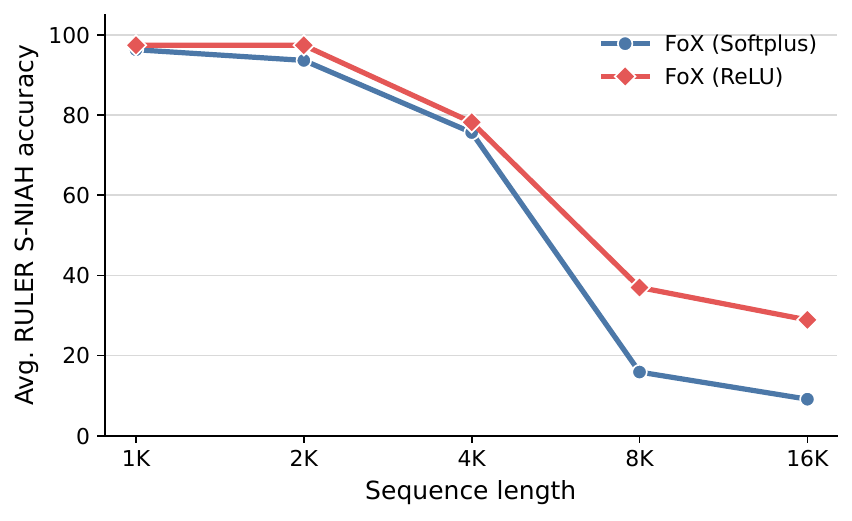}
        \caption{RULER S-NIAH accuracy for \fox with \texttt{softplus} and
    \texttt{ReLU} decay parameterizations. Each point averages S-NIAH-1,
    S-NIAH-2, and S-NIAH-3. Both models are pretrained at 4K context length;
    8K and 16K test length extrapolation.}
        \label{fig:fox-relu-ruler}
    \end{minipage}
\end{figure}

We use the same \texttt{ReLU} parameterization in all four runs and add $\epsilon$
after scaling the controller output by the per-head slope $\gamma$:
\[
    \gamma=e^A,\qquad
    \delta_i=\operatorname{ReLU}\!\left(\vw^\top \vx_i+c\right),\qquad
    \alpha_i=\gamma\delta_i+\epsilon,\qquad
    \widetilde{b}_{ij}=-(i-j)\alpha_i.
\]
At $\epsilon=0$, we recover the default \qdecay model.
For $\epsilon>0$, even when $\delta_i=0$, the effective decay is $\epsilon$
and the query cannot recover \nope.
Average RULER recall drops as the floor increases (\Cref{fig:qdecay-floor-ablation}).

\subsection{\texttt{ReLU} parameterization for forget gates improves \fox}
\label{app:fox_relu}

We compare the original \texttt{softplus} parameterization in \fox
with a \texttt{ReLU} parameterization that can set the predicted decay exactly
to zero. For a comparison shared by both runs, we average accuracy across the
RULER S-NIAH-1, S-NIAH-2, and S-NIAH-3 tasks at each sequence length.

The two parameterizations are similar through the 4K pretraining length.
Beyond it, \texttt{ReLU} improves average accuracy. 
Allowing exact zero decay therefore improves
\fox{}'s length extrapolation.

\subsection{\qdecay on top of \fox}
\label{app:qdecay_fox}

\begin{figure}[!htb]
    \centering
    \includegraphics[trim=0 318.39 0 0,clip,width=0.48\linewidth]{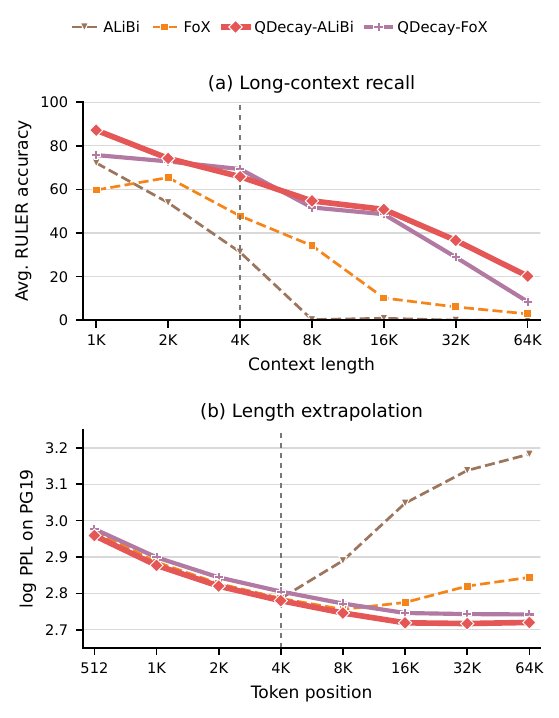}\\[2pt]
    \begin{minipage}[t]{0.48\linewidth}
        \centering
        \includegraphics[trim=0 158.39 0 26,clip,width=1\linewidth]{figures/qdecay_fox.pdf}
    \end{minipage}\hfill
    \begin{minipage}[t]{0.48\linewidth}
        \centering
        \includegraphics[trim=0 0 0 186,clip,width=1\linewidth]{figures/qdecay_fox.pdf}
    \end{minipage}
    \caption{\textbf{The \qdecay controller on \alibi versus on \fox} at 800M/30B scale.
    \textbf{(a)} Average RULER accuracy through 64K.
    \textbf{(b)} \texttt{pg19} cumulative log perplexity through 64K.
    Dashed vertical lines mark the 4K pretraining context length.}
    \label{fig:qdecay-fox}
\end{figure}

The controller $\delta_i$ can be applied to any additive decay. Here we
instantiate it on the accumulated \fox bias,
$\widetilde b_{ij}=\delta_i\cdot b^{\fox}_{ij}$ with
$b^{\fox}_{ij}=-\sum_{t=j+1}^{i}\gamma_t$ (\Cref{sec:background}), and
call the result \qdecay-\fox. The controller uses the same \texttt{ReLU}
parameterization and the same geometric per-head initialization as
\qdecay-\alibi; the \fox forget gate is initialized so that every
increment $\gamma_t$ equals one, so the two models coincide at
initialization and differ only in whether the accumulated decay is
data-dependent. We train an 800M model with the same setup as
\Cref{sec:experiments} and compare it with \alibi, \fox, and
\qdecay-\alibi (\Cref{tab:qdecay-fox,fig:qdecay-fox}).

\begin{table}[!htb]
    \centering
    \caption{\textbf{The \qdecay controller on \alibi versus on \fox.}
    Results at 800M/30B scale. Language-modeling perplexity, evaluation accuracy, and
    recall, each averaged across the same tasks as \Cref{tab:main-results}.}
    \label{tab:qdecay-fox}
    \footnotesize
    \begin{tabular}{lccc}
        \toprule
        Model & LM ppl. $\downarrow$ & LM eval. $\uparrow$ & Recall $\uparrow$ \\
        \midrule
        \alibi
            & 16.4 & 50.8 & \textbf{57.5} \\
        \fox
            & 16.2 & 51.1 & 51.3 \\
        \addlinespace[2pt]
        \rowcolor{red!8}
        \qdecay-\alibi
            & 16.2 & 50.5 & 56.6 \\
        \rowcolor{red!8}
        \qdecay-\fox
            & \textbf{15.9} & \textbf{51.8} & \underline{57.4} \\
        \bottomrule
    \end{tabular}
\end{table}

\FloatBarrier %

%% file: sections/07-appendix.tex
\section{Worked example of \qdecay on attention logits}
\label{app:softmax-example}

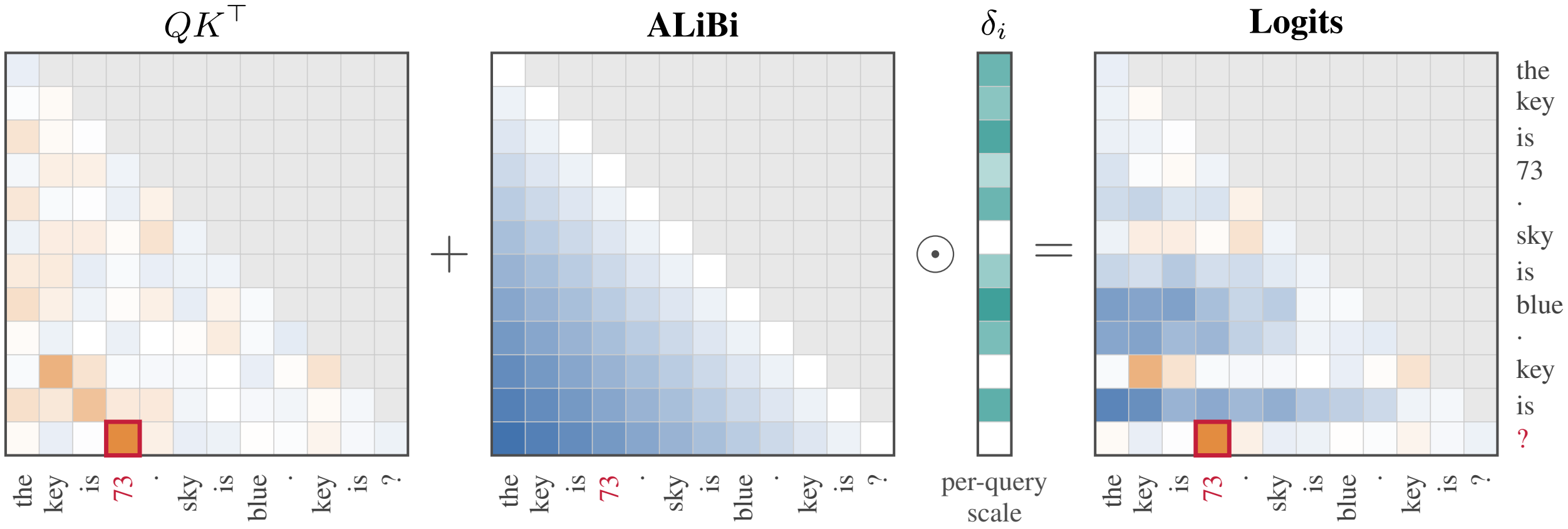
\begin{figure}[!htb]
    \centering
    \resizebox{\linewidth}{!}{\input{figures/fig1_softmax}}
    \caption{
        \textbf{\qdecay controls the intensity of any decay-based additive encoding at read time.}
        Each query $i$ (row) predicts a scale $\delta_i$ that multiplies its row of the \alibi bias $b_{ij}=-\gamma(i-j)$ before the softmax.
        All matrices share one color scale: warm is positive and blue is negative, so darker blue in the \alibi bias is stronger decay.
        Rows with $\delta_i>0$ push distant keys down and keep a recency bias.
        Rows with $\delta_i=0$ (``sky'', the second ``key'', and ``?'') remove the decay and recover \nope for that query: their logits are exactly the $QK^\top$ row, so ``?'' keeps its strong match to the distant needle ``73'' (outlined).
        Since $\delta_i$ is chosen per query, decaying one row does not affect the next.
    }
    \label{fig:qdecay-softmax-example}
\end{figure}

\Cref{fig:qdecay-softmax-example} walks through \qdecay-\alibi on a twelve-token sequence, showing the raw $QK^\top$ logits, the \alibi bias, the per-query controller $\delta_i$, and the resulting logits.
Rows with $\delta_i=0$ recover \nope for that query, so the final ``?'' still reads the distant needle ``73'' even though the preceding rows decay it.

\section{Complementarity with multiplicative encodings}
\label{app:complementary}

\begin{figure}[!htb]
    \centering
    \includegraphics[trim=0 306.64 0 0,clip,width=0.48\linewidth]{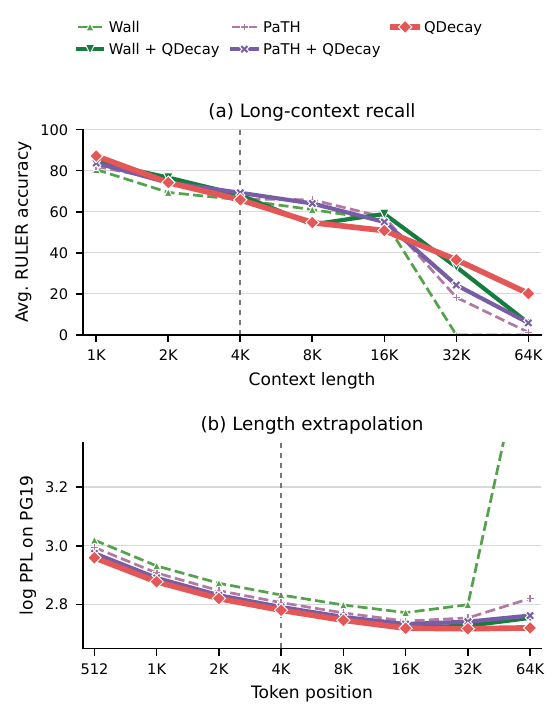}\\[2pt]
    \begin{minipage}[t]{0.48\linewidth}
        \centering
        \includegraphics[trim=0 152.64 0 38,clip,width=1\linewidth]{figures/multiplicative_hybrids.pdf}
    \end{minipage}\hfill
    \begin{minipage}[t]{0.48\linewidth}
        \centering
        \includegraphics[trim=0 0 0 192,clip,width=1\linewidth]{figures/multiplicative_hybrids.pdf}
    \end{minipage}
    \caption{\textbf{Additive \qdecay improves multiplicative encodings on long-context recall and extrapolation} at 800M/30B scale.
    \textbf{(a)} Average RULER accuracy through 64K.
    \textbf{(b)} \texttt{pg19} cumulative log perplexity through 64K.
    Dashed vertical lines mark the 4K pretraining context length.
    Beyond it, the \qdecay hybrids degrade more gracefully than \wall or
    \pathpe alone.}
    \label{fig:multiplicative-hybrids}
\end{figure}

\Cref{tab:multiplicative-complementarity,fig:multiplicative-hybrids} report the full results for the
800M/30B hybrids of \Cref{sec:complementary}, which interleave a
multiplicative encoding (\wall or \pathpe) layer with a \qdecay layer
throughout the network.

\begin{table}[!htb]
    \centering
    \caption{\textbf{Additive \qdecay improves multiplicative encodings.}
    Results at 800M/30B scale. Language-modeling perplexity, evaluation accuracy, and
    recall, each averaged across the same tasks as \Cref{tab:main-results}.}
    \label{tab:multiplicative-complementarity}
    \footnotesize
    \begin{tabular}{lccc}
        \toprule
        Model & LM ppl. $\downarrow$ & LM eval. $\uparrow$ & Recall $\uparrow$ \\
        \midrule
        \wall
            & 17.2 & 49.4 & 55.6 \\
        \rowcolor{red!8}
        \wall{} + \qdecay
            & \textbf{15.4} & \underline{51.4} & \underline{58.8} \\
        \addlinespace[2pt]
        \pathpe
            & 16.6 & 50.6 & 56.3 \\
        \rowcolor{red!8}
        \pathpe{} + \qdecay
            & \underline{15.9} & \textbf{51.6} & \textbf{59.7} \\
        \addlinespace[2pt]
        \rowcolor{red!8}
        \qdecay
            & 16.2 & 50.5 & 56.6 \\
        \bottomrule
    \end{tabular}
\end{table}

Adding \qdecay to \wall as a hybrid improves perplexity and recall.
Adding \qdecay to \pathpe as a hybrid improves the same metrics.
The hybrids also remain stable on \texttt{pg19} through 64K unlike \wall and \pathpe alone.

\section{\texorpdfstring{\qdecay controller attached to multiplicative decays}{QDecay controller attached to multiplicative decays}}
\label{app:qdecay-wall}

The \qdecay controller is not limited to additive decays. For a multiplicative
decay $\mM_{ij}$ (\Cref{sec:background}), the controller can be instantiated as an exponent:
\begin{equation}
    s_{ij} = \vq_i^\top (\mM_{ij})^{\delta_i} \vk_j .
\end{equation}
As in the additive case, $\delta_i\to0$ removes the decay and recovers \nope
for query $i$, while $\delta_i=1$ leaves the underlying encoding unchanged.

\paragraph{\qdecay-\wall.}
As a first step, we consider a scalar version of \wall, in which each head
uses a single scalar decay $\alpha_t\in(0,1]$ shared across channels, so that
$\mM_{ij}=\big(\prod_{t=j+1}^{i}\alpha_t\big)\mI$. Attaching the controller gives
\begin{equation}
    s_{ij} = \Big(\prod_{t=j+1}^{i}\alpha_t\Big)^{\delta_i}\,\vq_i^\top\vk_j,
    \qquad
    \delta_i = \sigma\!\left(\vw^\top\vx_i + c\right).
\end{equation}
Note that the sigmoid $\sigmoid$ keeps $\delta_i$ strictly between 0 and 1, so a query can weaken the decay of
\wall but cannot turn it off entirely to recover \nope exactly, at least with the current sigmoid parameterization.

\begin{figure}[!htb]
    \centering
    \includegraphics[width=0.5\linewidth]{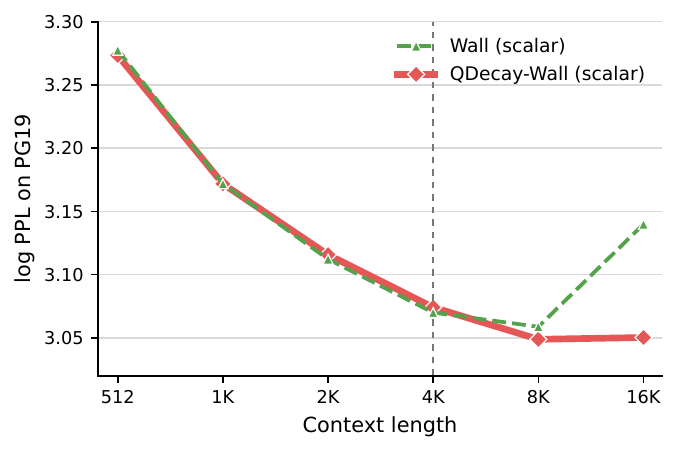}
    \caption{\textbf{\qdecay on a multiplicative decay.}
    \texttt{pg19} log perplexity of scalar \wall with and without the \qdecay
    controller, for 250M models pretrained at 4K (dashed line).}
    \label{fig:qdecay-wall-pg19}
\end{figure}

\paragraph{Results.}
We train scalar \wall and \qdecay-\wall at the 250M/10B scale with the setup of
\Cref{sec:lm} and evaluate log perplexity on \texttt{pg19} up to 16K
(\Cref{fig:qdecay-wall-pg19}). The two models match within the 4K pretraining
length. Beyond it, the perplexity of scalar \wall rises at 16K, whereas that of
\qdecay-\wall stays flat up to 16K.
\par

\section{\texorpdfstring{Comparison with \rope + YaRN}{Comparison with RoPE + YaRN}}
\label{app:yarn}

A common approach to extending \rope beyond its pretraining length is to rescale its rotary frequencies.
We evaluate this approach without fine-tuning using YaRN~\citep{peng2024yarn}, which combines NTK-by-parts frequency interpolation ($\alpha=1$, $\beta=32$) with attention temperature scaling, $\sqrt{1/t}=1+0.1\ln s$.

We consider two variants.
In the \emph{dynamic} variant, the scale depends on the evaluation length, $s=\max(1,T/L)$, where $L=4\text{K}$ is the pretraining length and $T\in\{4\text{K},8\text{K},16\text{K},32\text{K},64\text{K}\}$.
We recompute the full prefix at each scale.
At $T=L$, this recovers plain \rope exactly.
In the \emph{static} variant, we fix $s=16$, targeting 64K, at all evaluation lengths.

\begin{figure}[!htb]
    \centering
    \begin{minipage}[t]{0.49\linewidth}
        \centering
        \includegraphics[width=\linewidth]{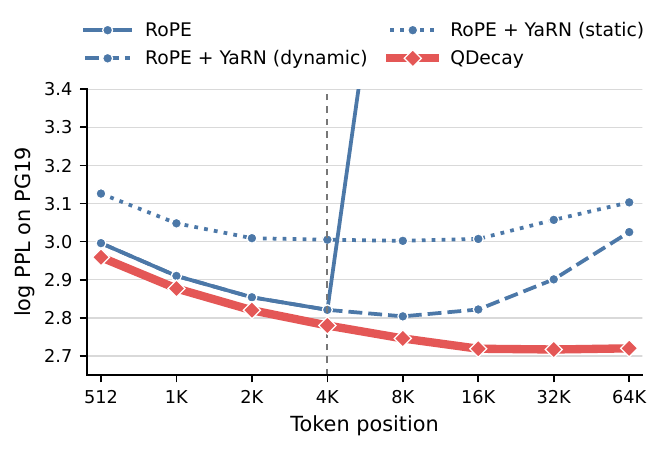}
    \end{minipage}\hfill
    \begin{minipage}[t]{0.49\linewidth}
        \centering
        \includegraphics[width=\linewidth]{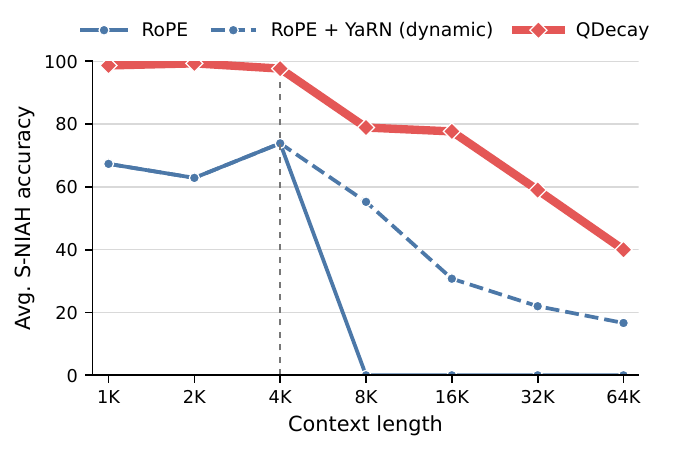}
    \end{minipage}
    \caption{\textbf{\rope with inference-time YaRN vs.\ \qdecay.}
    Left: \texttt{pg19} \citep{rae2019compressive} cumulative log perplexity for the 800M \rope model
    with inference-time YaRN compared to \qdecay. Right: RULER S-NIAH accuracy averaged over the three
    single-needle tasks.}
    \label{fig:yarn-pg19}
\end{figure}

YaRN prevents the perplexity divergence observed with plain \rope (\Cref{fig:yarn-pg19}, left).
Nevertheless, \qdecay achieves lower perplexity than both variants at every evaluated length, without inference-time adjustments.
The advantage is more pronounced on long-context recall (\Cref{fig:yarn-pg19}, right).
Thus, while inference-only YaRN improves \rope's length extrapolation, it does not match \qdecay's long-range recall in our experiments.
\par

\section{\texorpdfstring{Comparison with hand-designed hybrids}{Comparison with hand-designed hybrids}}
\label{app:hybrid-baselines}

We compare \qdecay with diverse hand-designed hybrids from the literature, all trained at the 250M/10B scale with the setup of \Cref{sec:lm}:
\begin{itemize}[leftmargin=*]
    \item \alibi + \nope (1:1 layers):
    \alibi and \nope layers are interleaved at a 1:1 ratio.
    \item \nape \citep{vasylenko2026long}:
    In every layer, half of the heads use \alibi and the other half use \nope.
    Following \citet{vasylenko2026long}, we train it with SSMax \citep{nakanishi2025scalable},
    which scales the attention logits with the logarithm of the context length.
    \item \rope + \nope (3:1 layers):
    The sliding-window \rope and full-attention \nope recipe of \Cref{tab:drop-in-replacement},
    with the Llama 4 scaling of the \nope attention logits \citep{llama4}.
\end{itemize}

\begin{table}[!htb]
    \centering
    \caption{Comparison of \qdecay with hand-designed hybrids at the 250M/10B scale.
    LM ppl.\ is averaged across the same tasks as \Cref{tab:main-results}, and
    RULER scores are averaged across tasks.
    The 8K and 16K columns evaluate extrapolation beyond the 4K pretraining context length.}
    \label{tab:hybrid-baselines}
    \small
    \setlength{\tabcolsep}{6pt}
    \begin{tabular}{lcccccc}
        \toprule
        & & \multicolumn{5}{c}{RULER (averaged across tasks) $\uparrow$} \\
        \cmidrule(lr){3-7}
        Model & LM ppl. $\downarrow$ & 1K & 2K & 4K & 8K & 16K \\
        \midrule
        \alibi + \nope (1:1 layers)
            & 31.2 & 47.7 & 55.4 & 51.2 & 1.0 & 0.0 \\
        \rope + \nope (3:1 layers, Llama 4 scaling)
            & 36.0 & 52.5 & 52.5 & 28.6 & 16.7 & 10.2 \\
        \nape (SSMax scaling)
            & 32.0 & 55.4 & 51.8 & 48.3 & 34.1 & 15.3 \\
        \rowcolor{red!8}
        \qdecay
            & \textbf{29.1} & \textbf{60.8} & \textbf{57.3} & \textbf{56.1}
            & \textbf{49.4} & \textbf{33.6} \\
        \bottomrule
    \end{tabular}%
\end{table}

\qdecay has the lowest perplexity and the highest RULER accuracy at every context length (\Cref{tab:hybrid-baselines}).
The gap is largest beyond the 4K pretraining length.

One possible explanation for the gap is that \qdecay chooses its own hybrid.
Existing hybrids fix by hand which layers or heads use \nope,
whereas \qdecay learns where to turn off the decay for each query (\Cref{sec:why-qdecay-works}).

Note that \qdecay uses no logit scaling.
Such scaling is complementary to the position encoding and can be applied to \qdecay as well.

\section{\texorpdfstring{Comparison with \texttt{CABLE}}{Comparison with CABLE}}
\label{app:cable}

\texttt{CABLE} \citep{veisi2025cable} is closely related to \qdecay: both let the current query adjust the strength of the decay.
\texttt{CABLE} scales a learned cumulative bias with a \texttt{softplus} weight, whereas \qdecay uses a \texttt{ReLU} weight that can reach exactly zero.
We train \texttt{CABLE} at the 250M/10B scale with the setup of \Cref{sec:lm}.
\par

\begin{table}[!htb]
    \centering
    \caption{Comparison of \qdecay with \texttt{CABLE} at the 250M/10B scale.
    Val.\ ppl.\ is the perplexity on the FineWeb-Edu validation set, and
    RULER scores are averaged across tasks.
    The 8K and 16K columns evaluate extrapolation beyond the 4K pretraining context length.}
    \label{tab:cable}
    \small
    \setlength{\tabcolsep}{6pt}
    \begin{tabular}{lcccccc}
        \toprule
        & & \multicolumn{5}{c}{RULER (averaged across tasks) $\uparrow$} \\
        \cmidrule(lr){3-7}
        Model & Val. ppl. $\downarrow$ & 1K & 2K & 4K & 8K & 16K \\
        \midrule
        \texttt{CABLE}
            & \textbf{11.09} & \textbf{66.3} & 55.4 & 41.8 & 34.2 & 26.4 \\
        \rowcolor{red!8}
        \qdecay
            & 11.29 & 60.8 & \textbf{57.3} & \textbf{56.1}
            & \textbf{49.4} & \textbf{33.6} \\
        \bottomrule
    \end{tabular}%
\end{table}

\qdecay outperforms \texttt{CABLE} on RULER from 2K through 16K (\Cref{tab:cable}), with the largest gap at and beyond the 4K pretraining length.
This is consistent with our \texttt{softplus} ablation (\Cref{app:qdecay_softplus_ablation}): a strictly positive weight leaves some decay that accumulates over long contexts.
\texttt{CABLE} has a lower average validation perplexity.
We attribute this mainly to its learned  \fox-style decay.
The \qdecay controller is complementary to \fox and can be attached to it
as well (\Cref{app:qdecay_fox}).
\par

\section{Learned \qdecay decay rates}
\label{app:qdecay-alpha-heatmaps}

We measure the effective query-dependent decay
$\alpha_i=e^{A_h}\operatorname{ReLU}(\vw^\top\vx_i+c)$ for every layer and attention head across tokens.
For each model, we evaluate across 4K length five RULER S-NIAH-2 examples and five SWDE examples.
This yields $\sim$24K tokens.
We then average $\alpha_i$ over these tokens separately for every layer--head pair.

\begin{figure}[!htb]
    \centering
    \includegraphics[trim=0 9 0 0,clip,height=253.4bp]{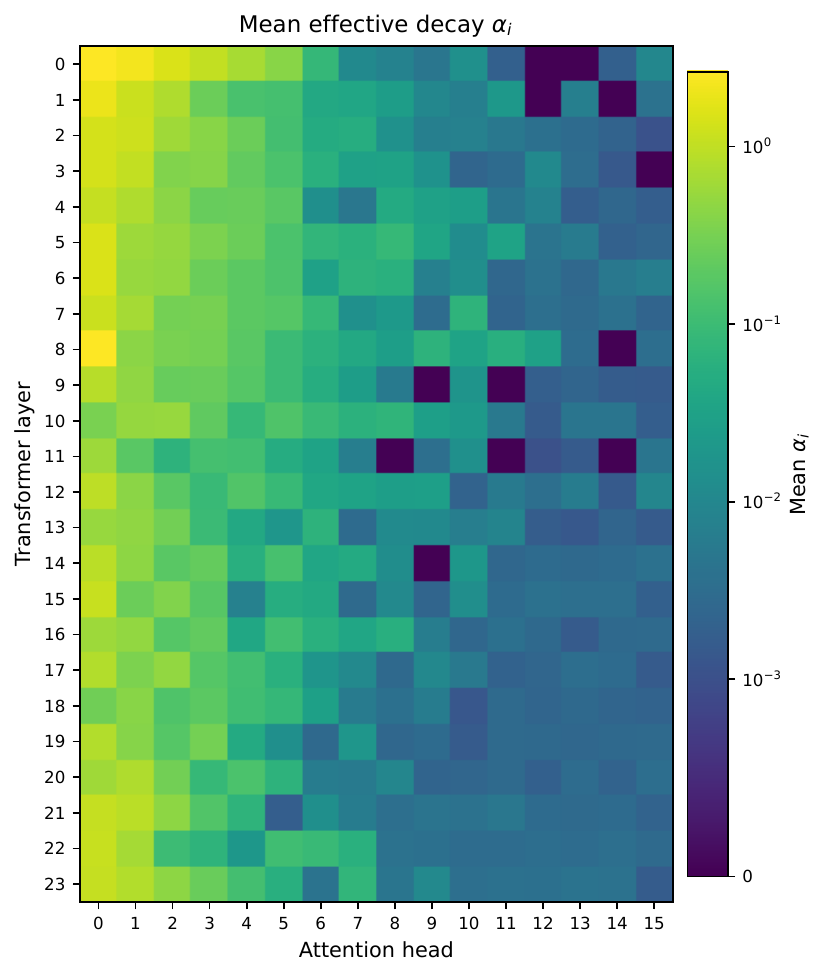}%
    \hspace{2.5em}%
    \includegraphics[height=250.3bp]{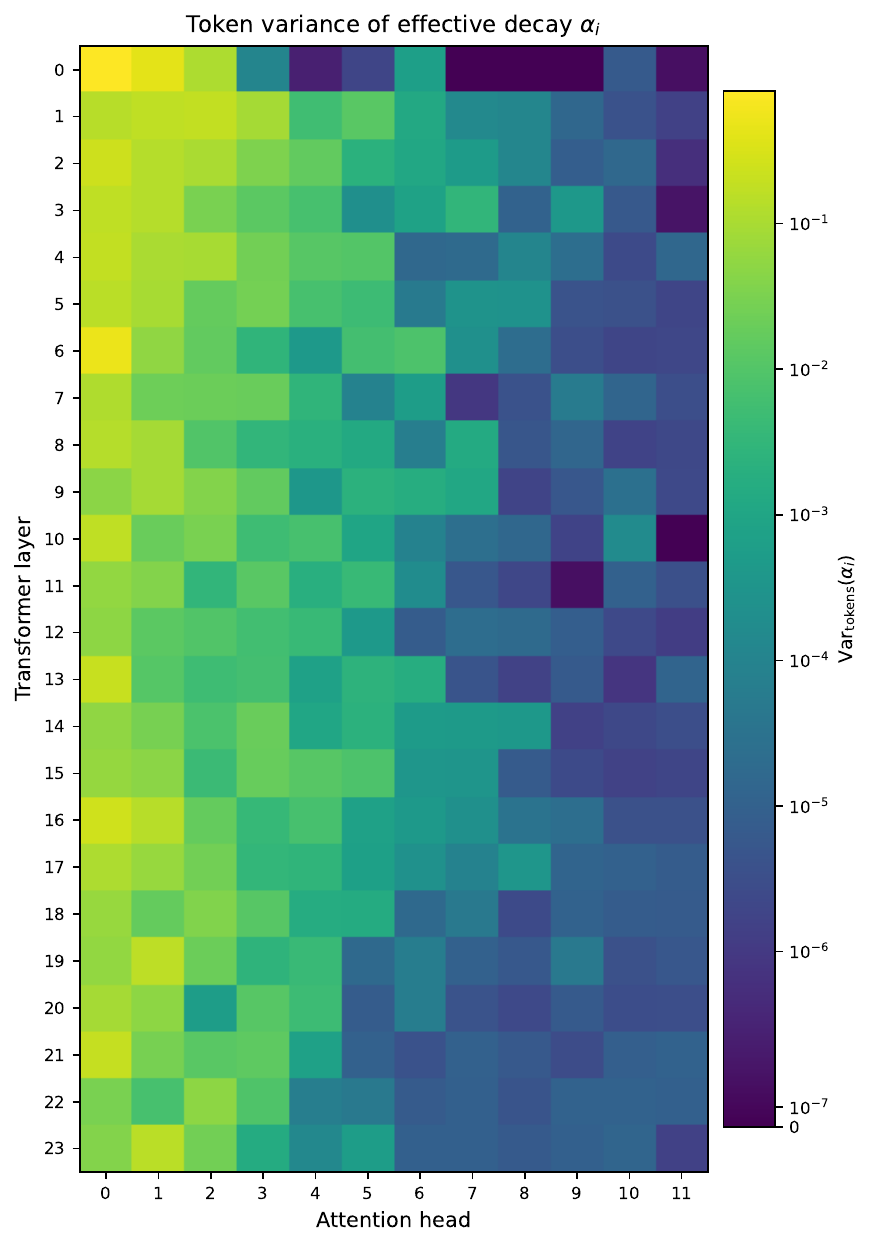}
    \caption{\textbf{(Left)} Mean effective decay $\alpha_i$ for every layer and attention head
    in the 800M \qdecay model with the Mamba-2-style geometric
    initialization. Each cell averages over the pooled query tokens described
    above; means below $0.001$ are snapped to zero for display.
    \textbf{(Right)} Token-level variance of the effective decay $\alpha_i$ for every
    layer and attention head in the 250M \qdecay model. Each cell reports the variance over $\sim$24K tokens.}
    \label{fig:qdecay-alpha-800m}
    \label{fig:qdecay-alpha-variance-250m}
\end{figure}

\Cref{fig:qdecay-alpha-800m}~(left) shows the resulting means for the 800M model.
An average decay below $0.001$ across tokens is effectively \nope.
For visual clarity, we therefore snap such layer--head means to zero in both
plots. As in the 250M model
(\Cref{fig:qdecay-alpha-250m}), the 800M learned decays span several orders of magnitude and include near-\nope heads throughout the network, including the \textbf{first layer.}

\paragraph{Effect of initialization on the learned pattern.}
Within each layer, the ordering of heads from strong decay to near-\nope
in \Cref{fig:qdecay-alpha-250m,fig:qdecay-alpha-800m} reflects the
Mamba-2-style geometric initialization of the per-head slopes $\gamma$
(\Cref{sec:qdecay}): heads initialized with smaller slopes are the ones
that settle closest to \nope.
The within-layer structure of the heatmaps is therefore inherited from the
initialization rather than discovered from scratch, whereas the
\emph{across-layer} pattern, in particular the emergence of \nope in the
first layer, is not prescribed by the initialization, which is identical
for every layer.
\Cref{app:qdecay_init_ablation} compares this geometric initialization
against a uniform one.

\Cref{fig:qdecay-alpha-variance-250m}~(right) reports the token-level variance for
the 250M model over the same pooled queries. As discussed in
\Cref{sec:alpha-dynamic}, 287 of the 288 heads have nonzero variance,
showing that the learned decay changes across tokens even within a head.
\Cref{fig:alpha-prefill-answer} shows this token-level behavior on a RULER S-NIAH-1 prompt for two heads.

\section{\texorpdfstring{Why does \wall collapse beyond the pretraining length?}{Why does Wall collapse beyond the pretraining length?}}
\label{app:wall-collapse}

\wall retains strong RULER accuracy up to 16K and then drops sharply beyond (\Cref{tab:medium-ruler-sniah,tab:medium-ruler-other}).
We investigate the reasons behind this.

\begin{figure}[!htb]
    \centering
    \includegraphics[width=0.6\linewidth]{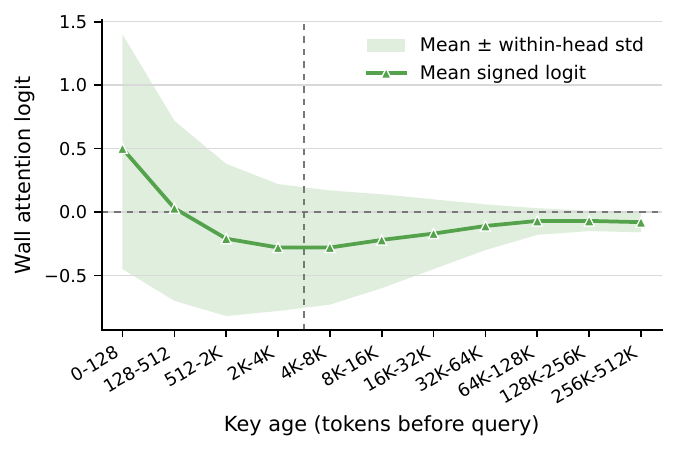}
    \caption{\textbf{\wall attention logits contract towards zero as keys become older.}
    Mean attention logit (line) and mean $\pm$ average within-head
    standard deviation as a function of key age, for the 800M \wall
    model, averaged over all layers and heads.
    The dashed vertical line marks the 4K pretraining length.
    As the accumulated decay contracts toward zero, all old keys end up with a
    similar logit no matter the content, so the query token can no longer distinguish among old keys.}
    \label{fig:wall-logit-contraction}
\end{figure}

\paragraph{The logits contract toward zero.}
\Cref{sec:discussion} in the main text argues that the accumulated channel-wise decay $\mM_{ij}$ of \wall shrinks the logit $\vq_i^\top\mM_{ij}\vk_j$ toward $0$ rather than $-\infty$.
\Cref{fig:wall-logit-contraction} measures this empirically in the 800M \wall model: at a query position of 512K, we bin keys by their age (distance to the query) and report the mean attention logit together with the average within-head standard deviation, averaged over all 24 layers and 16 heads.

Recent keys receive logits with a wide spread, so the model can still discriminate among them.
As keys age, both the mean logit and its spread shrink toward zero, and for the oldest keys the logits would become nearly identical.
At this point old keys are indistinguishable from one another: the softmax distributes its mass almost uniformly over a growing set of stale keys, and the correct key is drowned out.
This is the mechanism described in \Cref{sec:discussion}, observed empirically.

\paragraph{\wall becomes degenerate at 64K.} By 64K, the stale keys have accumulated enough attention mass that the output vector becomes a near-uniform average over the distant past, and the model breaks down.
Inspecting the RULER generations confirms this: at 64K, \wall produces degenerate, gibberish output rather than English, and this is exactly the length at which its \texttt{pg19} perplexity also breaks (\Cref{fig:pg19-log-ppl}).
The zeros in \Cref{tab:medium-ruler-sniah,tab:medium-ruler-other} therefore reflect \wall collapsing at long context.
\par

\section{Performance}
\subsection{Training}
\label{sec:training_speed}
\paragraph{Training speed} In \Cref{tab:training-cost}, we show wall-clock training time for all our methods at the 800M scale.
All methods are trained for the same number of gradient steps (57,600).
We use official implementations of each method wherever possible. We implement \alibi via FlexAttention.
The \qdecay numbers in \Cref{tab:training-cost} are from a simple FlexAttention implementation, designed for simplicity and ease of experimentation.
For production workloads, one can use our fast FlashAttention-3 training kernels
(\Cref{tab:training-kernels}).

We found that \pathpe and \wall impose significant additional training memory overhead, exceeding the GPU capacity at this configuration, so for these methods we reduce the microbatch size and use gradient accumulation.

\begin{table}[!htb]
\centering
\caption{End-to-end training time at 800M scale. Measures the total wall-clock time taken for training to completion (not evaluation). All models are trained on identical infrastructure, on 1 node with 8 NVIDIA H100 GPUs.
\qdecay and \alibi are implemented with FlexAttention, which is a bit slower than FlashAttention.
The gray \qdecay row is the ease-of-experimentation FlexAttention version, with a modest training time ($\sim 34\%$) and GPU memory ($\sim 9\%$) overhead compared to FlashAttention with \rope, mostly due to FlexAttention itself.
We provide a throughput comparison of the fast \qdecay training kernels in the next table.}
\label{tab:training-cost}
\small
\setlength{\tabcolsep}{5pt}
\begin{tabular}{llcccc}
\toprule
 & Layer & Micro- & Peak GPU & \multicolumn{2}{c}{Wall-clock training time} \\
\cmidrule(lr){5-6}
Model & implementation & batch & mem. (GB) & Runtime (hr) & Rel. to \rope \\
\midrule
\rope          & FlashAttention             & 8 & 63.3 & 16.8 & 1.00 \\
\fox           & \texttt{fla} forgetting-attention & 8 & 64.4 & 20.5 & 1.22 \\
\alibi       & FlexAttention & 8 & 69.1 & 20.6 & 1.23 \\
\textcolor{gray}{\qdecay} & \textcolor{gray}{FlexAttention} & \textcolor{gray}{8} & \textcolor{gray}{69.2} & \textcolor{gray}{22.5} & \textcolor{gray}{1.34} \\
\pathpe          & \texttt{fla} PaTH                 & 4 & 44.8 & 28.1 & 1.68 \\
\wall          & Tilde Triton                      & 4 & 44.7 & 44.2 & 2.64 \\
\bottomrule
\end{tabular}
\end{table}

\paragraph{Training kernels} In \Cref{tab:training-kernels}, we show fast \qdecay training kernel throughput that matches \rope.
We develop \qdecay training kernels on top of FlashAttention-3 (FA3) \citep{shah2024flashattention3}.
\Cref{tab:training-kernels} compares the forward + backward time of the \qdecay kernel with FA3 + \rope on an NVIDIA H100, at a fixed 32K tokens per batch.
At the smaller head dimension of 64, the \qdecay kernel is within about 10\% of FA3 + \rope.
At the larger head dimensions of 96 and 128, which are used when models are scaled up, \qdecay matches FA3 + \rope.
\par

\begin{table}[!htb]
\centering
\caption{Forward + backward time (ms) of FlashAttention-3 (FA3) + \rope and of the \qdecay training kernel, measured on an NVIDIA H100 at a fixed 32K tokens per batch.}
\label{tab:training-kernels}
\footnotesize
\renewcommand{\arraystretch}{0.94}
\setlength{\tabcolsep}{6pt}
\begin{tabular}{ccccc}
\toprule
Batch size & Sequence length & FA3 + \rope (ms) & \qdecay (ms) & \qdecay / \rope \\
\midrule
\multicolumn{5}{l}{\textit{12 heads, head dimension 64}} \\
32 & 1K & 0.799 & 0.732 & 0.92$\times$ \\
16 & 2K & 1.107 & 1.109 & 1.00$\times$ \\
8 & 4K & 1.783 & 1.858 & 1.04$\times$ \\
4 & 8K & 3.073 & 3.339 & 1.09$\times$ \\
2 & 16K & 5.737 & 6.250 & 1.09$\times$ \\
\midrule
\multicolumn{5}{l}{\textit{32 heads, head dimension 64}} \\
32 & 1K & 2.111 & 1.982 & 0.94$\times$ \\
16 & 2K & 2.913 & 2.976 & 1.02$\times$ \\
8 & 4K & 4.732 & 5.040 & 1.07$\times$ \\
4 & 8K & 8.275 & 8.937 & 1.08$\times$ \\
2 & 16K & 15.262 & 16.812 & 1.10$\times$ \\
\midrule
\multicolumn{5}{l}{\textit{16 heads, head dimension 96}} \\
8 & 4K & 3.364 & 3.265 & 0.97$\times$ \\
2 & 16K & 11.018 & 10.804 & 0.98$\times$ \\
\midrule
\multicolumn{5}{l}{\textit{8 heads, head dimension 128}} \\
8 & 4K & 2.081 & 1.985 & 0.95$\times$ \\
2 & 16K & 6.626 & 6.760 & 1.02$\times$ \\
\bottomrule
\end{tabular}%
\end{table}

\subsection{Inference}
\label{sec:inference_speed}

\begin{figure}[!htb]
    \centering
    \begin{subfigure}{\linewidth}
        \centering
        \includegraphics[width=\linewidth]{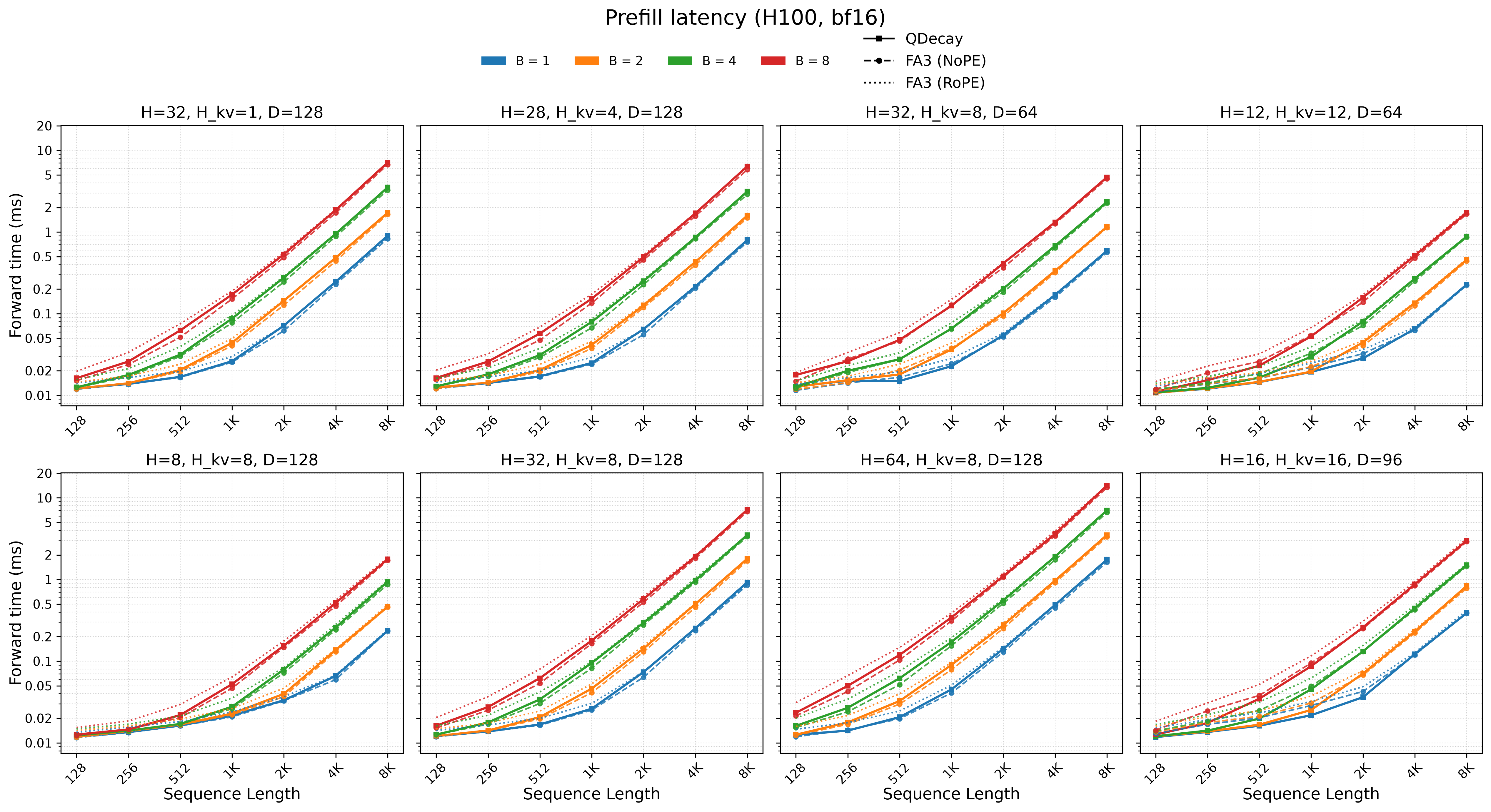}
        \caption{Prefill}
        \label{fig:qdecay-inference-speed-prefill}
    \end{subfigure}

    \vspace{0.5em}
    \begin{subfigure}{\linewidth}
        \centering
        \includegraphics[width=\linewidth]{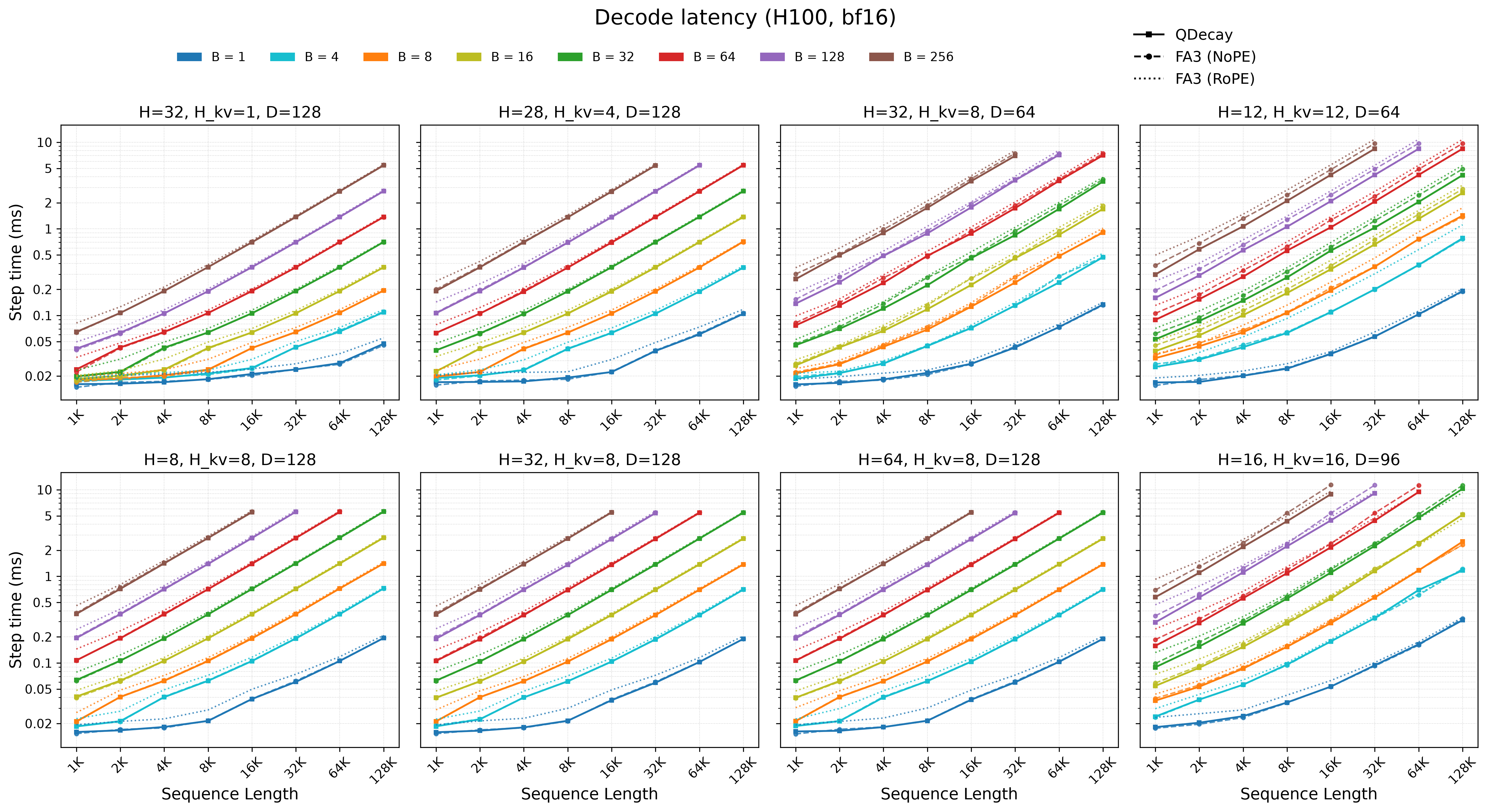}
        \caption{Decode}
        \label{fig:qdecay-inference-speed-decode}
    \end{subfigure}
    \caption{(a) Prefill and (b) decode timings for Flash-Attention 3 with \nope (i.e., without any positional encoding), and with \rope; and for \qdecay. Each panel is one head configuration: $H$ is the number of query heads, $H_{kv}$ is the number of key/value heads ($H > H_{kv}$ in the GQA/MQA setting), and $D$ is the head dimension. Axes are log-log. Prefill is causal. Decode involves one new query per sequence against a contiguous KV cache of the given length, including the timing for the write of the new token's key/value into the KV cache.}
    \label{fig:qdecay-inference-speed}
\end{figure}

\paragraph{Inference speed} We develop fast inference-time kernels for both (batched) prefill and decode for \qdecay (\qdecay-\alibi), based on a fork of FlashAttention3 (FA3) \citep{shah2024flashattention3}. We implement our modifications as a simple patch on top of the FlashAttention3 code, as most of the logic is shared with standard FA3. We compare to native FA3 with no positional encoding (``FA3-\nope''), and to FA3 with \rope (``FA3-\rope'').
We benchmark our inference kernels on NVIDIA H100 GPUs using \texttt{bf16} precision.
Results are in \Cref{fig:qdecay-inference-speed}. 
QDecay does not impose meaningful additional overhead in any setting. (In fact, we are able to obtain slightly better performance than even FA3-\nope in certain settings. This is not an inherent property of \qdecay; rather, this is due to tiling optimizations we implemented that are also compatible with FA3 but not in the stock FA3 implementation.)
For prefill, FA3-\rope applies \rope as a separate kernel using the Liger \rope kernel \citep{hsu2024liger}. For decode, FA3-\rope uses FA3's fused decode path (which fuses the \rope computation with the main attention computations). We benchmarked different standard open-source approaches for FA3 with \rope and found each of these to be the fastest for their setting.

\paragraph{Inference Memory} \qdecay does not modify the KV-cache, as it is an additive encoding. Thus, the retained memory of \qdecay during inference is the same as that of NoPE, aside from the memory for the controller parameters themselves (less than 0.1\% of total parameter memory at our model sizes). (Compared to \nope, \rope also has to retain the cos/sin tables in memory, which is a fixed small additional memory overhead.) The peak memory increase compared to $\nope$ is less than 1\% (\qdecay requires a $B \times H \times T$ additional temporary fp32 tensor for prefill and $B \times H$ for decode, which is negligible compared to the other $O(BHTD)$-size tensors involved in the main attention computation).

\clearpage
\section{Detailed Experimental Results}
\label{app:detailed-results}

\subsection{Training details}
\label{app:training}

\paragraph{Models and data.}
We pretrain decoder-only Transformers on FineWeb-Edu
\citep{penedo2024fineweb}, using the Llama-2 tokenizer and a context length
of 4K tokens. At small scale, we train 250M-scale models for 10B tokens
with 24 layers, 12 attention heads, and hidden dimension 768
(\texttt{24L12H768D}). At medium scale, we train 800M-scale models for
30B tokens with 24 layers, 16 attention heads, and hidden dimension 1536
(\texttt{24L16H1536D}), following \citet{afzal2026raven}. The medium-scale
\pathpe model instead uses 12 attention heads because the \texttt{fla}
kernel requires head size 128.

\paragraph{Optimization.}
All models use AdamW with $(\beta_1,\beta_2)=(0.9,0.95)$, weight decay
$0.1$, and gradient clipping at $1.0$. Each global batch contains 128
sequences, or approximately 0.5M tokens. We warm up for 2,000 steps
(approximately 1B tokens) and then use cosine learning-rate decay. At
small scale, the learning rate decays from $8\times10^{-4}$ to
$8\times10^{-5}$; at medium scale, it decays from $4\times10^{-4}$ to
$4\times10^{-5}$. We use training seed 42. Within each scale, we hold
the data, backbone, token budget, and optimization fixed across methods.
Exact parameter counts and training runs are in
\Cref{tab:small-runs,tab:medium-runs}.

\FloatBarrier %
\subsection{Evaluation details}
\label{app:evaluation}

After pretraining, we evaluate zero-shot on standard short-context
language-modeling benchmarks and on real-world recall tasks
(${\sim}2$K tokens) using \texttt{lm-eval-harness}
\citep{eval-harness}. 

\emph{LM ppl.} averages perplexity on the FineWeb-Edu validation set, LAMBADA, and
WikiText. 

\emph{LM eval.} averages zero-shot accuracy on LAMBADA, PIQA,
HellaSwag, WinoGrande, ARC-Easy, and ARC-Challenge. 

\emph{Recall}
averages SWDE, FDA, and SQuAD. 

For long-context language-modeling evaluation, we use PG19 \citep{rae2019compressive}.

Finally, we average RULER accuracy
\citep{hsieh2024ruler} across seven retrieval and state-tracking tasks:
S-NIAH-1--3, MK1, MK2, MQ, and MV. Each task is evaluated on 300 samples
at context lengths 1K--16K and on 100 samples at 32K and 64K, where the
quadratic cost of attention makes evaluation substantially slower.
Evaluations at 8K--64K test extrapolation beyond the 4K pretraining
length. 

For long-document tasks, we use LongBench \citep{bai2024longbench}:
\texttt{qasper} and \texttt{multifieldqa\_en} (single-document QA),
\texttt{hotpotqa}, \texttt{2wikimqa}, and \texttt{musique} (multi-document QA),
and \texttt{gov\_report}, \texttt{qmsum}, and \texttt{multi\_news} (summarization).
We report F1 for QA and ROUGE-L for summarization.
We group examples by context length in tokens (0--4K, 4--8K, 8--16K, and 16K+)
and average each task category over its datasets, excluding buckets with fewer than 4 examples.
Per-dataset results are in \Cref{app:longbench}.
\par

\FloatBarrier %
\subsection{Long-context extension details}
\label{app:extension}

For the long-context extension experiment (\Cref{sec:extension}), we start
from the 800M/30B \rope, \alibi, \fox, \wall, \pathpe, and \qdecay checkpoints pretrained at 4K.
We continue training on 128K-token sequences from the train split of \texttt{pg19} \citep{rae2019compressive} for 100 steps with 8 sequences per step (${\sim}$105M tokens), using a learning rate of $10^{-5}$ for all models.

The cost of attention is substantially more at 128K, so we finetune for only a few steps.
This also reflects how long-context extension is often kept short in production, compared to pretraining.
Further, long-context data is hard to find, so learning in a few steps is desirable -- stress-testing data efficiency of each position encoding.

For \rope, we report two extension recipes: adjusted base frequency (ABF) \citep{roziere2023code} with $\theta=1$M,
and YaRN \citep{peng2024yarn} with a scale factor of 32.
For ABF, we tested four values of $\theta$: 100K, 500K, 1M, and 5M
(\Cref{tab:rope-base-sweep}).
After fine-tuning, we evaluate the single-needle RULER tasks (S-NIAH-1--3) at 128K context length on 25 samples per task.
\Cref{tab:long-context-extension-full} gives the per-task scores for the models in
\Cref{tab:long-context-extension}.
With 25 samples per task, one sample is worth 4 points, so small differences among the baselines are within noise; the gap between \qdecay and the strongest baseline (52.0 vs.\ 21.3 on average) is well beyond it.

\begin{table}[!htb]
    \centering
    \begin{minipage}[t]{0.55\linewidth}
    \caption{RULER S-NIAH accuracy at 128K after fine-tuning the 800M models
    on 128K \texttt{pg19} sequences.}
    \label{tab:long-context-extension-full}
    \end{minipage}\hfill
    \begin{minipage}[t]{0.41\linewidth}
    \caption{\rope base-frequency sweep after fine-tuning at 128K (\texttt{pg19} perplexity and S-NIAH average at 128K).}
    \label{tab:rope-base-sweep}
    \end{minipage}

    \vspace{-0.5\baselineskip}
    \begin{minipage}[t]{0.55\linewidth}
    \footnotesize
    \begin{tabularx}{\linewidth}[t]{@{}lYYYY@{}}
        \toprule
        Model & S-NIAH-1 & S-NIAH-2 & S-NIAH-3 & Avg. \\
        \midrule
        \rope ($\theta{=}1$M) & 40.0 & 4.0 & 0.0 & 14.7 \\
        \rope (YaRN) & 52.0 & 4.0 & 4.0 & 20.0 \\
        \alibi & 0.0 & 4.0 & 4.0 & 2.7 \\
        \fox & 48.0 & 12.0 & 4.0 & 21.3 \\
        \wall & 24.0 & 4.0 & 4.0 & 10.7 \\
        \pathpe & 16.0 & 12.0 & 4.0 & 10.7 \\
        \qdecay & \textbf{100.0} & \textbf{40.0} & \textbf{16.0} & \textbf{52.0} \\
        \bottomrule
    \end{tabularx}
    \end{minipage}\hfill
    \begin{minipage}[t]{0.41\linewidth}
    \footnotesize
    \begin{tabularx}{\linewidth}[t]{@{}lYY@{}}
        \toprule
        \rope base $\theta$ & \texttt{pg19} PPL $\downarrow$ & S-NIAH avg. $\uparrow$ \\
        \midrule
        100K & 23.77          & 0.0 \\
        500K & 13.44          & 0.0 \\
        1M   & \textbf{12.85} & \textbf{14.7} \\
        5M   & 13.28          & 2.7 \\
        \bottomrule
    \end{tabularx}
    \end{minipage}
\end{table}

\FloatBarrier %
\subsection{Model configurations and runs}

\begin{table}[!htb]
    \centering
    \begin{minipage}[t]{0.48\linewidth}
    \caption{Small-scale model sizes and training runs. Parameter counts are in millions.}
    \label{tab:small-runs}
    \end{minipage}\hfill
    \begin{minipage}[t]{0.48\linewidth}
    \caption{Medium-scale model sizes and training runs. Parameter counts are in
    millions.}
    \label{tab:medium-runs}
    \end{minipage}

    \vspace{-0.5\baselineskip}
    \begin{minipage}[t]{0.48\linewidth}
    \footnotesize
    \begin{tabularx}{\linewidth}[t]{@{}lY@{}}
        \toprule
        Model & Parameters \\ %
        \midrule
        \rope
            & 219.1 \\
        \alibi
            & 219.1 \\
        \fox
            & 219.3 \\
        \wall
            & 233.2 \\
        \pathpe
            & 220.5 \\
        \nope
            & 219.1 \\
        \qdecay
            & 219.3 \\
        \bottomrule
    \end{tabularx}
    \end{minipage}\hfill
    \begin{minipage}[t]{0.48\linewidth}
    \footnotesize
    \begin{tabularx}{\linewidth}[t]{@{}lY@{}}
        \toprule
        Model & Parameters \\ %
        \midrule
        \rope
            & 777.9 \\
        \alibi
            & 777.9 \\
        \fox
            & 778.4 \\
        \wall
            & 834.5 \\
        \pathpe
            & 780.8 \\
        \qdecay
            & 778.4 \\
                \bottomrule
    \end{tabularx}
    \end{minipage}
\end{table}

\FloatBarrier %
\subsection{Per-dataset language modeling and recall}

\begin{table}[!htb]
    \centering
        \caption{Small-scale language modeling results. PIQA, HellaSwag, ARC-e, and ARC-c use normalized accuracy; LAMBADA and WinoGrande use raw accuracy.}
    \label{tab:app-small-lm}
    \footnotesize
    \begin{tabularx}{\linewidth}[t]{@{}l*{11}{Y}@{}}
        \toprule
        & \multicolumn{4}{c}{Perplexity $\downarrow$}
        & \multicolumn{7}{c}{LM evaluation $\uparrow$} \\
        \cmidrule(lr){2-5}
        \cmidrule(lr){6-12}
        Model & Val. & LMB. & Wiki. & Avg.
            & LMB. & PIQA & Hella. & Wino. & ARC-e & ARC-c & Avg. \\
        \midrule
        \rope
            & 12.0 & 65.3 & 32.7 & 36.7
            & 28.5 & 63.8 & 34.4 & 52.3 & 48.5 & 24.7 & 42.0 \\
        \alibi
            & 11.4 & 45.8 & 30.3 & 29.2
            & 31.8 & 64.4 & 36.4 & 50.6 & 48.4 & 25.7 & 42.9 \\
        \fox
            & 11.3 & 51.7 & 29.4 & 30.8
            & 30.4 & 64.9 & 36.4 & 50.4 & 48.6 & 27.5 & 43.0 \\
        \wall
            & 12.0 & 57.6 & 31.2 & 33.6
            & 30.3 & 63.0 & 34.6 & 51.0 & 48.7 & 25.3 & 42.2 \\
        \pathpe
            & 11.6 & 47.0 & 30.3 & 29.6
            & 32.1 & 63.8 & 35.5 & 50.7 & 46.2 & 25.7 & 42.3 \\
        \nope
            & 13.8 & 124.6 & 40.0 & 59.5
            & 22.7 & 61.9 & 30.7 & 50.4 & 43.9 & 25.3 & 39.2 \\
        \qdecay
            & 11.3 & 46.6 & 29.3 & 29.1
            & 31.2 & 64.1 & 36.9 & 51.8 & 49.4 & 26.0 & 43.2 \\
        \bottomrule
    \end{tabularx}
\end{table}

\begin{table}[!htb]
    \centering
        \caption{Medium-scale language modeling results. PIQA, HellaSwag, ARC-e, and ARC-c use normalized accuracy; LAMBADA and WinoGrande use raw accuracy.}
    \label{tab:app-medium-lm}
    \footnotesize
    \begin{tabularx}{\linewidth}[t]{@{}l*{11}{Y}@{}}
        \toprule
        & \multicolumn{4}{c}{Perplexity $\downarrow$}
        & \multicolumn{7}{c}{LM evaluation $\uparrow$} \\
        \cmidrule(lr){2-5}
        \cmidrule(lr){6-12}
        Model & Val. & LMB. & Wiki. & Avg.
            & LMB. & PIQA & Hella. & Wino. & ARC-e & ARC-c & Avg. \\
        \midrule
        \rope
            & 9.0 & 23.7 & 21.4 & 18.0
            & 38.7 & 69.7 & 47.1 & 53.4 & 57.5 & 30.7 & 49.5 \\
        \alibi
            & 8.7 & 20.3 & 20.1 & 16.4
            & 40.0 & 69.2 & 49.1 & 53.3 & 60.4 & 32.9 & 50.8 \\
        \fox
            & 8.7 & 19.9 & 19.9 & 16.2
            & 39.9 & 70.6 & 49.1 & 53.6 & 62.1 & 31.2 & 51.1 \\
        \wall
            & 8.9 & 21.5 & 21.2 & 17.2
            & 40.0 & 68.8 & 47.2 & 53.5 & 56.7 & 30.5 & 49.4 \\
        \pathpe
            & 8.7 & 20.4 & 20.6 & 16.6
            & 40.8 & 68.3 & 48.3 & 53.4 & 60.5 & 32.0 & 50.6 \\
        \nope
            & 9.4 & 27.3 & 22.2 & 19.6
            & 36.2 & 68.2 & 44.1 & 52.9 & 57.4 & 29.8 & 48.1 \\
        \qdecay
            & 8.6 & 20.2 & 19.7 & 16.2
            & 40.7 & 69.5 & 49.5 & 53.4 & 59.3 & 30.7 & 50.5 \\
                \bottomrule
    \end{tabularx}
\end{table}

\begin{table}[!htb]
    \centering
    \begin{minipage}[t]{0.48\linewidth}
    \caption{Small-scale recall results.}
    \label{tab:app-small-recall}
    \end{minipage}\hfill
    \begin{minipage}[t]{0.48\linewidth}
    \caption{Medium-scale recall results.}
    \label{tab:app-medium-recall}
    \end{minipage}

    \vspace{-0.5\baselineskip}
    \begin{minipage}[t]{0.48\linewidth}
    \footnotesize
    \begin{tabularx}{\linewidth}[t]{@{}lYYYY@{}}
        \toprule
        Model & SWDE & FDA & SQuAD & Avg. \\
        \midrule
        \rope & 44.3 & 22.4 & 31.7 & 32.8 \\
        \alibi & 43.7 & 44.9 & 32.9 & 40.5 \\
        \fox & 37.5 & 34.4 & 33.0 & 35.0 \\
        \wall & 48.1 & 50.1 & 30.4 & 42.9 \\
        \pathpe & 53.5 & 41.7 & 31.5 & 42.2 \\
        \nope & 18.9 & 23.8 & 24.7 & 22.5 \\
        \qdecay & 50.7 & 45.0 & 32.8 & 42.8 \\
        \bottomrule
    \end{tabularx}
    \end{minipage}\hfill
    \begin{minipage}[t]{0.48\linewidth}
    \footnotesize
    \begin{tabularx}{\linewidth}[t]{@{}lYYYY@{}}
        \toprule
        Model & SWDE & FDA & SQuAD & Avg. \\
        \midrule
        \rope & 60.7 & 60.8 & 40.9 & 54.1 \\
        \alibi & 64.3 & 65.7 & 42.4 & 57.5 \\
        \fox & 56.8 & 56.2 & 41.0 & 51.3 \\
        \wall & 62.5 & 63.5 & 40.7 & 55.6 \\
        \pathpe & 61.4 & 66.1 & 41.4 & 56.3 \\
        \nope & 59.6 & 67.0 & 38.6 & 55.1 \\
        \qdecay & 63.7 & 64.4 & 41.8 & 56.6 \\
                \bottomrule
    \end{tabularx}
    \end{minipage}
\end{table}

\FloatBarrier %
\subsection{Per-task RULER results}
\label{app:ruler}

\begin{table}[!htb]
    \centering
    \setlength{\tabcolsep}{2pt}
    \scriptsize
    \caption{Small-scale RULER S-NIAH accuracy across context lengths. The 8K and 16K columns evaluate extrapolation beyond the 4K pretraining context length. A dash denotes an unavailable evaluation.}
    \label{tab:small-ruler-sniah}
    \begin{adjustbox}{max width=\linewidth}%
    \begin{tabular*}{\linewidth}{@{\extracolsep{\fill}}l*{15}{r}@{}}
        \toprule
        & \multicolumn{5}{c}{S-NIAH-1}
        & \multicolumn{5}{c}{S-NIAH-2}
        & \multicolumn{5}{c}{S-NIAH-3} \\
        \cmidrule(lr){2-6}
        \cmidrule(lr){7-11}
        \cmidrule(lr){12-16}
        Model
            & 1K & 2K & 4K & 8K & 16K
            & 1K & 2K & 4K & 8K & 16K
            & 1K & 2K & 4K & 8K & 16K \\
        \midrule
        \rope
            & 100.0 & 100.0 & 50.0 & 0.0 & 0.0
            & 88.0 & 100.0 & 60.0 & 0.0 & 0.0
            & 87.0 & 71.0 & 3.0 & 0.0 & 0.0 \\
        \alibi
            & 100.0 & 100.0 & 95.7 & 1.7 & 0.7
            & 100.0 & 100.0 & 100.0 & 0.3 & 0.0
            & 96.3 & 96.3 & 78.3 & 0.0 & 0.0 \\
        \fox
            & 100.0 & 100.0 & 91.0 & 33.0 & 17.7
            & 100.0 & 99.0 & 98.0 & 12.3 & 2.7
            & 89.0 & 82.0 & 38.0 & 2.3 & 7.0 \\
        \wall
            & 99.3 & 99.0 & 99.7 & 94.3 & 80.0
            & 100.0 & 100.0 & 99.7 & 91.3 & 49.0
            & 96.7 & 98.0 & 83.3 & 36.0 & 6.0 \\
        \pathpe
            & 100.0 & 100.0 & 97.3 & 90.0 & 63.3
            & 100.0 & 100.0 & 99.7 & 93.7 & 12.0
            & 89.0 & 85.7 & 75.7 & 19.7 & 2.7 \\
        \nope
            & 0.3 & 30.0 & 3.7 & 0.0 & 0.0
            & 2.3 & 95.3 & 93.7 & 0.0 & 0.0
            & 0.0 & 60.3 & 8.7 & 0.0 & 0.0 \\
        \qdecay
            & 100.0 & 100.0 & 100.0 & 100.0 & 99.3
            & 100.0 & 100.0 & 100.0 & 99.0 & 61.3
            & 97.7 & 97.3 & 95.3 & 53.3 & 9.3 \\
        \bottomrule
    \end{tabular*}%
    \end{adjustbox}
\end{table}

\begin{table}[!htb]
    \centering
    \setlength{\tabcolsep}{2pt}
    \scriptsize
    \caption{Small-scale RULER accuracy on the non-S-NIAH tasks across context lengths.}
    \label{tab:small-ruler-other}
    \begin{adjustbox}{max width=\linewidth}%
    \begin{tabular*}{\linewidth}{@{\extracolsep{\fill}}l*{20}{r}@{}}
        \toprule
        & \multicolumn{5}{c}{MK1}
        & \multicolumn{5}{c}{MK2}
        & \multicolumn{5}{c}{MQ}
        & \multicolumn{5}{c}{MV} \\
        \cmidrule(lr){2-6}
        \cmidrule(lr){7-11}
        \cmidrule(lr){12-16}
        \cmidrule(lr){17-21}
        Model
            & 1K & 2K & 4K & 8K & 16K
            & 1K & 2K & 4K & 8K & 16K
            & 1K & 2K & 4K & 8K & 16K
            & 1K & 2K & 4K & 8K & 16K \\
        \midrule
        \rope
            & 32.0 & 47.0 & 32.0 & 0.0 & 0.0
            & 5.0 & 0.0 & 0.0 & 0.0 & 0.0
            & 23.2 & 23.8 & 18.2 & 0.0 & 0.0
            & 12.5 & 25.2 & 19.2 & 0.0 & 0.0 \\
        \alibi
            & 52.7 & 57.0 & 60.0 & 1.0 & 0.0
            & 11.3 & 3.3 & 2.7 & 0.0 & 0.0
            & 28.0 & 27.0 & 26.9 & 0.1 & 0.0
            & 45.0 & 26.1 & 26.4 & 0.4 & 0.0 \\
        \fox
            & 33.0 & 33.0 & 36.0 & 11.0 & 4.3
            & 6.0 & 1.0 & 0.0 & 0.3 & 0.0
            & 26.0 & 25.0 & 25.0 & 9.7 & 3.5
            & 30.5 & 27.2 & 23.5 & 7.5 & 1.8 \\
        \wall
            & 35.0 & 38.3 & 31.7 & 33.3 & 24.7
            & 3.7 & 0.3 & 0.0 & 0.0 & 0.0
            & 31.9 & 26.3 & 25.3 & 26.3 & 22.6
            & 38.9 & 26.9 & 25.1 & 26.7 & 23.8 \\
        \pathpe
            & 46.7 & 34.3 & 37.7 & 35.7 & 14.7
            & 7.7 & 1.3 & 0.7 & 0.0 & 0.3
            & 50.9 & 29.4 & 27.4 & 24.4 & 5.8
            & 56.8 & 26.6 & 25.5 & 25.3 & 7.8 \\
        \nope
            & 24.0 & 31.0 & 30.3 & 0.0 & 0.0
            & 0.0 & 1.0 & 0.3 & 0.0 & 0.0
            & 20.8 & 19.8 & 16.2 & 0.0 & 0.0
            & 21.8 & 26.7 & 24.8 & 0.0 & 0.0 \\
        \qdecay
            & 55.7 & 47.3 & 44.3 & 44.0 & 32.3
            & 11.3 & 5.0 & 3.0 & 0.7 & 0.3
            & 27.1 & 26.2 & 25.3 & 24.8 & 16.6
            & 33.7 & 24.8 & 24.7 & 24.2 & 15.9 \\
        \bottomrule
    \end{tabular*}%
    \end{adjustbox}
\end{table}

\begin{table}[!htb]
    \centering
    \setlength{\tabcolsep}{2pt}
    \scriptsize
    \caption{Medium-scale RULER S-NIAH accuracy across context lengths.}
    \label{tab:medium-ruler-sniah}
    \begin{adjustbox}{max width=\linewidth}%
    \begin{tabular*}{\linewidth}{@{\extracolsep{\fill}}l*{21}{r}@{}}
        \toprule
        & \multicolumn{7}{c}{S-NIAH-1}
        & \multicolumn{7}{c}{S-NIAH-2}
        & \multicolumn{7}{c}{S-NIAH-3} \\
        \cmidrule(lr){2-8}
        \cmidrule(lr){9-15}
        \cmidrule(lr){16-22}
        Model
            & 1K & 2K & 4K & 8K & 16K & 32K & 64K
            & 1K & 2K & 4K & 8K & 16K & 32K & 64K
            & 1K & 2K & 4K & 8K & 16K & 32K & 64K \\
        \midrule
        \rope
            & 100.0 & 100.0 & 84.0 & 0.0 & 0.0 & 0.0 & 0.0
            & 89.0 & 64.3 & 89.3 & 0.0 & 0.0 & 0.0 & 0.0
            & 13.0 & 24.3 & 48.3 & 0.0 & 0.0 & 0.0 & 0.0 \\
        \alibi
            & 100.0 & 99.7 & 94.0 & 0.0 & 0.0 & 0.0 & 0.0
            & 66.7 & 50.3 & 9.3 & 0.7 & 1.0 & 0.0 & 0.0
            & 51.0 & 9.0 & 0.0 & 0.0 & 0.0 & 0.0 & 0.0 \\
        \fox
            & 100.0 & 100.0 & 93.3 & 24.7 & 21.7 & 12.0 & 3.0
            & 46.7 & 81.3 & 10.0 & 90.0 & 19.3 & 8.0 & 3.0
            & 12.7 & 56.3 & 69.3 & 39.3 & 6.0 & 2.0 & 2.0 \\
        \wall
            & 99.7 & 100.0 & 99.7 & 99.0 & 99.3 & 0.0 & 0.0
            & 100.0 & 100.0 & 100.0 & 99.3 & 95.3 & 0.0 & 0.0
            & 97.3 & 98.3 & 95.7 & 91.0 & 68.0 & 0.0 & 0.0 \\
        \pathpe
            & 100.0 & 100.0 & 100.0 & 100.0 & 99.7 & 95.0 & 0.0
            & 100.0 & 100.0 & 100.0 & 100.0 & 98.0 & 5.0 & 1.0
            & 77.0 & 94.3 & 75.7 & 63.3 & 46.3 & 2.0 & 0.0 \\
        \qdecay
            & 100.0 & 100.0 & 100.0 & 78.7 & 94.3 & 97.0 & 95.0
            & 100.0 & 100.0 & 100.0 & 100.0 & 100.0 & 72.0 & 23.0
            & 96.0 & 98.0 & 93.0 & 58.0 & 38.7 & 8.0 & 2.0 \\
                \bottomrule
    \end{tabular*}%
    \end{adjustbox}
\end{table}

\begin{table}[!htb]
    \centering
    \setlength{\tabcolsep}{2pt}
    \scriptsize
    \caption{Medium-scale RULER accuracy on the non-S-NIAH tasks across context lengths.}
    \label{tab:medium-ruler-other}
    \begin{adjustbox}{max width=\linewidth}%
    \begin{tabular*}{\linewidth}{@{\extracolsep{\fill}}l*{28}{r}@{}}
        \toprule
        & \multicolumn{7}{c}{MK1}
        & \multicolumn{7}{c}{MK2}
        & \multicolumn{7}{c}{MQ}
        & \multicolumn{7}{c}{MV} \\
        \cmidrule(lr){2-8}
        \cmidrule(lr){9-15}
        \cmidrule(lr){16-22}
        \cmidrule(lr){23-29}
        Model
            & 1K & 2K & 4K & 8K & 16K & 32K & 64K
            & 1K & 2K & 4K & 8K & 16K & 32K & 64K
            & 1K & 2K & 4K & 8K & 16K & 32K & 64K
            & 1K & 2K & 4K & 8K & 16K & 32K & 64K \\
        \midrule
        \rope
            & 74.0 & 57.7 & 50.7 & 0.0 & 0.0 & 0.0 & 0.0
            & 41.7 & 28.0 & 8.3 & 0.0 & 0.0 & 0.0 & 0.0
            & 75.3 & 64.9 & 37.6 & 0.0 & 0.0 & 0.0 & 0.0
            & 94.8 & 60.3 & 34.7 & 0.0 & 0.0 & 0.0 & 0.0 \\
        \alibi
            & 76.0 & 54.7 & 5.7 & 1.3 & 2.7 & 0.0 & 0.0
            & 19.7 & 10.3 & 3.7 & 0.0 & 0.3 & 0.0 & 0.0
            & 95.0 & 76.3 & 50.3 & 0.0 & 0.4 & 0.0 & 0.0
            & 96.4 & 76.8 & 55.3 & 0.0 & 1.8 & 0.0 & 0.0 \\
        \fox
            & 57.7 & 58.0 & 57.3 & 40.0 & 13.7 & 8.0 & 6.0
            & 15.7 & 3.7 & 2.3 & 0.7 & 0.7 & 0.0 & 0.0
            & 89.7 & 74.4 & 53.8 & 20.8 & 4.5 & 5.8 & 2.8
            & 95.3 & 84.3 & 48.7 & 24.1 & 5.5 & 7.0 & 3.8 \\
        \wall
            & 61.3 & 53.7 & 52.0 & 43.3 & 43.3 & 0.0 & 0.0
            & 16.7 & 8.3 & 6.0 & 2.7 & 3.0 & 0.0 & 0.0
            & 94.3 & 64.7 & 53.5 & 47.9 & 41.0 & 0.0 & 0.0
            & 94.4 & 60.9 & 53.6 & 43.7 & 40.3 & 0.0 & 0.0 \\
        \pathpe
            & 71.3 & 63.3 & 61.0 & 68.7 & 64.0 & 11.0 & 4.0
            & 30.3 & 37.7 & 42.0 & 36.7 & 24.7 & 4.0 & 0.0
            & 96.8 & 70.2 & 50.0 & 49.8 & 36.5 & 6.2 & 1.2
            & 98.2 & 60.8 & 35.1 & 42.0 & 32.2 & 5.0 & 2.8 \\
        \qdecay
            & 67.0 & 71.3 & 63.0 & 60.7 & 56.3 & 45.0 & 16.0
            & 52.3 & 40.7 & 30.7 & 9.7 & 4.3 & 0.0 & 0.0
            & 96.3 & 54.2 & 37.8 & 38.0 & 24.3 & 10.2 & 1.5
            & 98.0 & 55.1 & 36.4 & 37.8 & 37.8 & 23.8 & 3.8 \\
                \bottomrule
    \end{tabular*}%
    \end{adjustbox}
\end{table}

\FloatBarrier %
\subsection{\texorpdfstring{Per-dataset LongBench results}{Per-dataset LongBench results}}
\label{app:longbench}

\Cref{tab:longbench-qa,tab:longbench-summ} report the per-dataset results behind \Cref{tab:longbench}, together with the number of examples $n$ in each context-length bucket.
Buckets with fewer than 4 examples are shown in gray and are excluded from the averages in \Cref{tab:longbench}; a dash denotes an empty bucket.
\par

\begin{table}[!htb]
    \centering
    \setlength{\tabcolsep}{2pt}
    \scriptsize
    \caption{Per-dataset LongBench QA results (F1) for the 800M models, grouped by context length. $n$ is the number of examples in each bucket. Gray entries have fewer than 4 examples and are excluded from the averages in \Cref{tab:longbench}.}
    \label{tab:longbench-qa}
    \begin{adjustbox}{max width=\linewidth}%
    \begin{tabular*}{\linewidth}{@{\extracolsep{\fill}}l*{20}{r}@{}}
        \toprule
        & \multicolumn{4}{c}{\texttt{qasper}}
        & \multicolumn{4}{c}{\texttt{multifieldqa\_en}}
        & \multicolumn{4}{c}{\texttt{hotpotqa}}
        & \multicolumn{4}{c}{\texttt{2wikimqa}}
        & \multicolumn{4}{c}{\texttt{musique}} \\
        \cmidrule(lr){2-5}
        \cmidrule(lr){6-9}
        \cmidrule(lr){10-13}
        \cmidrule(lr){14-17}
        \cmidrule(lr){18-21}
        Model
            & 0--4K & 4--8K & 8--16K & 16K+
            & 0--4K & 4--8K & 8--16K & 16K+
            & 0--4K & 4--8K & 8--16K & 16K+
            & 0--4K & 4--8K & 8--16K & 16K+
            & 0--4K & 4--8K & 8--16K & 16K+ \\
        $n$
            & 51 & 127 & 18 & 4
            & 33 & 41 & 70 & 6
            & \textcolor{gray}{3} & 19 & 67 & 111
            & 17 & 105 & 62 & 16
            & \textcolor{gray}{0} & \textcolor{gray}{1} & 15 & 184 \\
        \midrule
        \rope
            & 1.1 & 1.6 & 1.4 & 2.6
            & 12.2 & 2.8 & 3.5 & 1.3
            & \textcolor{gray}{10.5} & 0.0 & 0.3 & 0.6
            & 8.8 & 1.3 & 0.2 & 0.0
            & \textcolor{gray}{--} & \textcolor{gray}{0.0} & 1.8 & 0.4 \\
        \alibi
            & 7.0 & 3.3 & 2.1 & 0.6
            & 20.1 & 7.1 & 6.7 & 8.6
            & \textcolor{gray}{35.1} & 2.6 & 2.0 & 2.4
            & 12.0 & 6.8 & 4.0 & 2.1
            & \textcolor{gray}{--} & \textcolor{gray}{0.0} & 4.7 & 2.1 \\
        \fox
            & 4.7 & 4.5 & 2.1 & 1.0
            & 22.2 & 12.4 & 11.3 & 12.8
            & \textcolor{gray}{34.5} & 5.1 & 3.9 & 3.0
            & 10.9 & 10.6 & 6.7 & 4.7
            & \textcolor{gray}{--} & \textcolor{gray}{0.0} & 2.5 & 2.6 \\
        \wall
            & 2.2 & 2.4 & 2.1 & 0.0
            & 16.7 & 11.1 & 11.5 & 15.8
            & \textcolor{gray}{31.6} & 3.6 & 2.3 & 3.1
            & 10.3 & 3.8 & 2.2 & 1.3
            & \textcolor{gray}{--} & \textcolor{gray}{0.0} & 2.8 & 2.0 \\
        \pathpe
            & 4.9 & 4.0 & 2.6 & 2.7
            & 17.5 & 9.8 & 12.0 & 13.6
            & \textcolor{gray}{37.4} & 3.9 & 3.4 & 4.2
            & 11.4 & 10.4 & 7.7 & 4.8
            & \textcolor{gray}{--} & \textcolor{gray}{0.0} & 5.6 & 2.1 \\
        \qdecay
            & 7.1 & 5.4 & 5.0 & 9.3
            & 19.7 & 12.5 & 14.4 & 15.8
            & \textcolor{gray}{25.8} & 8.3 & 4.8 & 7.1
            & 11.2 & 11.0 & 7.9 & 5.9
            & \textcolor{gray}{--} & \textcolor{gray}{0.0} & 4.8 & 3.1 \\
        \bottomrule
    \end{tabular*}%
    \end{adjustbox}
\end{table}

\begin{table}[!htb]
    \centering
    \setlength{\tabcolsep}{2pt}
    \scriptsize
    \caption{Per-dataset LongBench summarization results (ROUGE-L) for the 800M models, grouped by context length. $n$ is the number of examples in each bucket. Gray entries have fewer than 4 examples and are excluded from the averages in \Cref{tab:longbench}.}
    \label{tab:longbench-summ}
    \begin{tabular*}{\linewidth}{@{\extracolsep{\fill}}l*{12}{r}@{}}
        \toprule
        & \multicolumn{4}{c}{\texttt{gov\_report}}
        & \multicolumn{4}{c}{\texttt{qmsum}}
        & \multicolumn{4}{c}{\texttt{multi\_news}} \\
        \cmidrule(lr){2-5}
        \cmidrule(lr){6-9}
        \cmidrule(lr){10-13}
        Model
            & 0--4K & 4--8K & 8--16K & 16K+
            & 0--4K & 4--8K & 8--16K & 16K+
            & 0--4K & 4--8K & 8--16K & 16K+ \\
        $n$
            & 12 & 52 & 94 & 42
            & \textcolor{gray}{1} & 27 & 88 & 84
            & 158 & 33 & 9 & \textcolor{gray}{0} \\
        \midrule
        \rope
            & 6.8 & 3.6 & 3.8 & 2.4
            & \textcolor{gray}{5.4} & 6.1 & 4.7 & 7.7
            & 12.3 & 3.7 & 5.0 & \textcolor{gray}{--} \\
        \alibi
            & 10.1 & 5.1 & 2.6 & 2.4
            & \textcolor{gray}{7.3} & 12.5 & 12.1 & 13.0
            & 9.1 & 5.2 & 5.6 & \textcolor{gray}{--} \\
        \fox
            & 8.3 & 12.5 & 3.3 & 4.4
            & \textcolor{gray}{7.9} & 13.1 & 12.6 & 9.6
            & 4.9 & 4.5 & 3.9 & \textcolor{gray}{--} \\
        \wall
            & 6.8 & 10.0 & 6.5 & 6.4
            & \textcolor{gray}{13.5} & 14.1 & 15.2 & 14.5
            & 11.6 & 11.8 & 9.6 & \textcolor{gray}{--} \\
        \pathpe
            & 10.6 & 14.7 & 9.9 & 8.4
            & \textcolor{gray}{5.4} & 5.1 & 8.7 & 10.9
            & 8.0 & 5.0 & 3.5 & \textcolor{gray}{--} \\
        \qdecay
            & 9.1 & 8.6 & 5.3 & 5.7
            & \textcolor{gray}{5.2} & 16.8 & 17.4 & 16.7
            & 12.8 & 9.5 & 11.0 & \textcolor{gray}{--} \\
        \bottomrule
    \end{tabular*}
\end{table}

%% file: figures/fig1_softmax.tex
\definecolor{decayBlue}{RGB}{33,90,160}
\definecolor{posWarm}{RGB}{222,120,30}
\definecolor{deltaTeal}{RGB}{0,128,120}
\definecolor{futureGray}{RGB}{232,232,232}
\definecolor{needleRed}{RGB}{196,30,58}
\begin{tikzpicture}
\begin{scope}[xshift=0.00cm,x=0.3cm,y=0.3cm]
\fill[decayBlue!10!white] (0,11) rectangle ++(1,1);
\fill[futureGray] (1,11) rectangle ++(1,1);
\fill[futureGray] (2,11) rectangle ++(1,1);
\fill[futureGray] (3,11) rectangle ++(1,1);
\fill[futureGray] (4,11) rectangle ++(1,1);
\fill[futureGray] (5,11) rectangle ++(1,1);
\fill[futureGray] (6,11) rectangle ++(1,1);
\fill[futureGray] (7,11) rectangle ++(1,1);
\fill[futureGray] (8,11) rectangle ++(1,1);
\fill[futureGray] (9,11) rectangle ++(1,1);
\fill[futureGray] (10,11) rectangle ++(1,1);
\fill[futureGray] (11,11) rectangle ++(1,1);
\fill[decayBlue!2!white] (0,10) rectangle ++(1,1);
\fill[posWarm!4!white] (1,10) rectangle ++(1,1);
\fill[futureGray] (2,10) rectangle ++(1,1);
\fill[futureGray] (3,10) rectangle ++(1,1);
\fill[futureGray] (4,10) rectangle ++(1,1);
\fill[futureGray] (5,10) rectangle ++(1,1);
\fill[futureGray] (6,10) rectangle ++(1,1);
\fill[futureGray] (7,10) rectangle ++(1,1);
\fill[futureGray] (8,10) rectangle ++(1,1);
\fill[futureGray] (9,10) rectangle ++(1,1);
\fill[futureGray] (10,10) rectangle ++(1,1);
\fill[futureGray] (11,10) rectangle ++(1,1);
\fill[posWarm!20!white] (0,9) rectangle ++(1,1);
\fill[posWarm!4!white] (1,9) rectangle ++(1,1);
\fill[decayBlue!1!white] (2,9) rectangle ++(1,1);
\fill[futureGray] (3,9) rectangle ++(1,1);
\fill[futureGray] (4,9) rectangle ++(1,1);
\fill[futureGray] (5,9) rectangle ++(1,1);
\fill[futureGray] (6,9) rectangle ++(1,1);
\fill[futureGray] (7,9) rectangle ++(1,1);
\fill[futureGray] (8,9) rectangle ++(1,1);
\fill[futureGray] (9,9) rectangle ++(1,1);
\fill[futureGray] (10,9) rectangle ++(1,1);
\fill[futureGray] (11,9) rectangle ++(1,1);
\fill[decayBlue!5!white] (0,8) rectangle ++(1,1);
\fill[posWarm!12!white] (1,8) rectangle ++(1,1);
\fill[posWarm!11!white] (2,8) rectangle ++(1,1);
\fill[decayBlue!7!white] (3,8) rectangle ++(1,1);
\fill[futureGray] (4,8) rectangle ++(1,1);
\fill[futureGray] (5,8) rectangle ++(1,1);
\fill[futureGray] (6,8) rectangle ++(1,1);
\fill[futureGray] (7,8) rectangle ++(1,1);
\fill[futureGray] (8,8) rectangle ++(1,1);
\fill[futureGray] (9,8) rectangle ++(1,1);
\fill[futureGray] (10,8) rectangle ++(1,1);
\fill[futureGray] (11,8) rectangle ++(1,1);
\fill[posWarm!18!white] (0,7) rectangle ++(1,1);
\fill[decayBlue!3!white] (1,7) rectangle ++(1,1);
\fill[decayBlue!1!white] (2,7) rectangle ++(1,1);
\fill[decayBlue!9!white] (3,7) rectangle ++(1,1);
\fill[posWarm!10!white] (4,7) rectangle ++(1,1);
\fill[futureGray] (5,7) rectangle ++(1,1);
\fill[futureGray] (6,7) rectangle ++(1,1);
\fill[futureGray] (7,7) rectangle ++(1,1);
\fill[futureGray] (8,7) rectangle ++(1,1);
\fill[futureGray] (9,7) rectangle ++(1,1);
\fill[futureGray] (10,7) rectangle ++(1,1);
\fill[futureGray] (11,7) rectangle ++(1,1);
\fill[decayBlue!8!white] (0,6) rectangle ++(1,1);
\fill[posWarm!13!white] (1,6) rectangle ++(1,1);
\fill[posWarm!13!white] (2,6) rectangle ++(1,1);
\fill[posWarm!3!white] (3,6) rectangle ++(1,1);
\fill[posWarm!21!white] (4,6) rectangle ++(1,1);
\fill[decayBlue!7!white] (5,6) rectangle ++(1,1);
\fill[futureGray] (6,6) rectangle ++(1,1);
\fill[futureGray] (7,6) rectangle ++(1,1);
\fill[futureGray] (8,6) rectangle ++(1,1);
\fill[futureGray] (9,6) rectangle ++(1,1);
\fill[futureGray] (10,6) rectangle ++(1,1);
\fill[futureGray] (11,6) rectangle ++(1,1);
\fill[posWarm!15!white] (0,5) rectangle ++(1,1);
\fill[posWarm!15!white] (1,5) rectangle ++(1,1);
\fill[decayBlue!11!white] (2,5) rectangle ++(1,1);
\fill[decayBlue!3!white] (3,5) rectangle ++(1,1);
\fill[decayBlue!10!white] (4,5) rectangle ++(1,1);
\fill[decayBlue!8!white] (5,5) rectangle ++(1,1);
\fill[decayBlue!7!white] (6,5) rectangle ++(1,1);
\fill[futureGray] (7,5) rectangle ++(1,1);
\fill[futureGray] (8,5) rectangle ++(1,1);
\fill[futureGray] (9,5) rectangle ++(1,1);
\fill[futureGray] (10,5) rectangle ++(1,1);
\fill[futureGray] (11,5) rectangle ++(1,1);
\fill[posWarm!24!white] (0,4) rectangle ++(1,1);
\fill[posWarm!11!white] (1,4) rectangle ++(1,1);
\fill[decayBlue!7!white] (2,4) rectangle ++(1,1);
\fill[posWarm!2!white] (3,4) rectangle ++(1,1);
\fill[posWarm!11!white] (4,4) rectangle ++(1,1);
\fill[decayBlue!11!white] (5,4) rectangle ++(1,1);
\fill[posWarm!9!white] (6,4) rectangle ++(1,1);
\fill[decayBlue!3!white] (7,4) rectangle ++(1,1);
\fill[futureGray] (8,4) rectangle ++(1,1);
\fill[futureGray] (9,4) rectangle ++(1,1);
\fill[futureGray] (10,4) rectangle ++(1,1);
\fill[futureGray] (11,4) rectangle ++(1,1);
\fill[posWarm!3!white] (0,3) rectangle ++(1,1);
\fill[decayBlue!8!white] (1,3) rectangle ++(1,1);
\fill[decayBlue!0!white] (2,3) rectangle ++(1,1);
\fill[decayBlue!9!white] (3,3) rectangle ++(1,1);
\fill[decayBlue!0!white] (4,3) rectangle ++(1,1);
\fill[posWarm!2!white] (5,3) rectangle ++(1,1);
\fill[posWarm!14!white] (6,3) rectangle ++(1,1);
\fill[decayBlue!3!white] (7,3) rectangle ++(1,1);
\fill[decayBlue!12!white] (8,3) rectangle ++(1,1);
\fill[futureGray] (9,3) rectangle ++(1,1);
\fill[futureGray] (10,3) rectangle ++(1,1);
\fill[futureGray] (11,3) rectangle ++(1,1);
\fill[decayBlue!3!white] (0,2) rectangle ++(1,1);
\fill[posWarm!57!white] (1,2) rectangle ++(1,1);
\fill[posWarm!21!white] (2,2) rectangle ++(1,1);
\fill[decayBlue!3!white] (3,2) rectangle ++(1,1);
\fill[decayBlue!4!white] (4,2) rectangle ++(1,1);
\fill[decayBlue!4!white] (5,2) rectangle ++(1,1);
\fill[decayBlue!0!white] (6,2) rectangle ++(1,1);
\fill[decayBlue!10!white] (7,2) rectangle ++(1,1);
\fill[posWarm!2!white] (8,2) rectangle ++(1,1);
\fill[posWarm!21!white] (9,2) rectangle ++(1,1);
\fill[futureGray] (10,2) rectangle ++(1,1);
\fill[futureGray] (11,2) rectangle ++(1,1);
\fill[posWarm!23!white] (0,1) rectangle ++(1,1);
\fill[posWarm!17!white] (1,1) rectangle ++(1,1);
\fill[posWarm!45!white] (2,1) rectangle ++(1,1);
\fill[posWarm!16!white] (3,1) rectangle ++(1,1);
\fill[posWarm!16!white] (4,1) rectangle ++(1,1);
\fill[decayBlue!6!white] (5,1) rectangle ++(1,1);
\fill[decayBlue!0!white] (6,1) rectangle ++(1,1);
\fill[decayBlue!4!white] (7,1) rectangle ++(1,1);
\fill[decayBlue!6!white] (8,1) rectangle ++(1,1);
\fill[posWarm!4!white] (9,1) rectangle ++(1,1);
\fill[decayBlue!5!white] (10,1) rectangle ++(1,1);
\fill[futureGray] (11,1) rectangle ++(1,1);
\fill[posWarm!4!white] (0,0) rectangle ++(1,1);
\fill[decayBlue!10!white] (1,0) rectangle ++(1,1);
\fill[decayBlue!1!white] (2,0) rectangle ++(1,1);
\fill[posWarm!85!white] (3,0) rectangle ++(1,1);
\fill[posWarm!11!white] (4,0) rectangle ++(1,1);
\fill[decayBlue!10!white] (5,0) rectangle ++(1,1);
\fill[decayBlue!8!white] (6,0) rectangle ++(1,1);
\fill[posWarm!1!white] (7,0) rectangle ++(1,1);
\fill[decayBlue!2!white] (8,0) rectangle ++(1,1);
\fill[posWarm!8!white] (9,0) rectangle ++(1,1);
\fill[decayBlue!4!white] (10,0) rectangle ++(1,1);
\fill[decayBlue!8!white] (11,0) rectangle ++(1,1);
\draw[step=1,draw=black!20,line width=0.25pt] (0,0) grid (12,12);
\draw[draw=black!70,line width=0.65pt] (0,0) rectangle (12,12);
\draw[draw=needleRed,line width=1.1pt] (3,0) rectangle ++(1,1);
\node[font=\small\bfseries] at (6.0,12.85) {$QK^{\top}$};
\node[font=\scriptsize,text=black!75,anchor=east,rotate=90] at (0.5,-0.15) {the};
\node[font=\scriptsize,text=black!75,anchor=east,rotate=90] at (1.5,-0.15) {key};
\node[font=\scriptsize,text=black!75,anchor=east,rotate=90] at (2.5,-0.15) {is};
\node[font=\scriptsize,text=needleRed,anchor=east,rotate=90] at (3.5,-0.15) {73};
\node[font=\scriptsize,text=black!75,anchor=east,rotate=90] at (4.5,-0.15) {.};
\node[font=\scriptsize,text=black!75,anchor=east,rotate=90] at (5.5,-0.15) {sky};
\node[font=\scriptsize,text=black!75,anchor=east,rotate=90] at (6.5,-0.15) {is};
\node[font=\scriptsize,text=black!75,anchor=east,rotate=90] at (7.5,-0.15) {blue};
\node[font=\scriptsize,text=black!75,anchor=east,rotate=90] at (8.5,-0.15) {.};
\node[font=\scriptsize,text=black!75,anchor=east,rotate=90] at (9.5,-0.15) {key};
\node[font=\scriptsize,text=black!75,anchor=east,rotate=90] at (10.5,-0.15) {is};
\node[font=\scriptsize,text=black!75,anchor=east,rotate=90] at (11.5,-0.15) {?};
\end{scope}
\node[font=\Large,text=black!70] at (3.97cm,1.80cm) {$+$};
\begin{scope}[xshift=4.35cm,x=0.3cm,y=0.3cm]
\fill[posWarm!0!white] (0,11) rectangle ++(1,1);
\fill[futureGray] (1,11) rectangle ++(1,1);
\fill[futureGray] (2,11) rectangle ++(1,1);
\fill[futureGray] (3,11) rectangle ++(1,1);
\fill[futureGray] (4,11) rectangle ++(1,1);
\fill[futureGray] (5,11) rectangle ++(1,1);
\fill[futureGray] (6,11) rectangle ++(1,1);
\fill[futureGray] (7,11) rectangle ++(1,1);
\fill[futureGray] (8,11) rectangle ++(1,1);
\fill[futureGray] (9,11) rectangle ++(1,1);
\fill[futureGray] (10,11) rectangle ++(1,1);
\fill[futureGray] (11,11) rectangle ++(1,1);
\fill[decayBlue!8!white] (0,10) rectangle ++(1,1);
\fill[posWarm!0!white] (1,10) rectangle ++(1,1);
\fill[futureGray] (2,10) rectangle ++(1,1);
\fill[futureGray] (3,10) rectangle ++(1,1);
\fill[futureGray] (4,10) rectangle ++(1,1);
\fill[futureGray] (5,10) rectangle ++(1,1);
\fill[futureGray] (6,10) rectangle ++(1,1);
\fill[futureGray] (7,10) rectangle ++(1,1);
\fill[futureGray] (8,10) rectangle ++(1,1);
\fill[futureGray] (9,10) rectangle ++(1,1);
\fill[futureGray] (10,10) rectangle ++(1,1);
\fill[futureGray] (11,10) rectangle ++(1,1);
\fill[decayBlue!15!white] (0,9) rectangle ++(1,1);
\fill[decayBlue!8!white] (1,9) rectangle ++(1,1);
\fill[posWarm!0!white] (2,9) rectangle ++(1,1);
\fill[futureGray] (3,9) rectangle ++(1,1);
\fill[futureGray] (4,9) rectangle ++(1,1);
\fill[futureGray] (5,9) rectangle ++(1,1);
\fill[futureGray] (6,9) rectangle ++(1,1);
\fill[futureGray] (7,9) rectangle ++(1,1);
\fill[futureGray] (8,9) rectangle ++(1,1);
\fill[futureGray] (9,9) rectangle ++(1,1);
\fill[futureGray] (10,9) rectangle ++(1,1);
\fill[futureGray] (11,9) rectangle ++(1,1);
\fill[decayBlue!23!white] (0,8) rectangle ++(1,1);
\fill[decayBlue!15!white] (1,8) rectangle ++(1,1);
\fill[decayBlue!8!white] (2,8) rectangle ++(1,1);
\fill[posWarm!0!white] (3,8) rectangle ++(1,1);
\fill[futureGray] (4,8) rectangle ++(1,1);
\fill[futureGray] (5,8) rectangle ++(1,1);
\fill[futureGray] (6,8) rectangle ++(1,1);
\fill[futureGray] (7,8) rectangle ++(1,1);
\fill[futureGray] (8,8) rectangle ++(1,1);
\fill[futureGray] (9,8) rectangle ++(1,1);
\fill[futureGray] (10,8) rectangle ++(1,1);
\fill[futureGray] (11,8) rectangle ++(1,1);
\fill[decayBlue!31!white] (0,7) rectangle ++(1,1);
\fill[decayBlue!23!white] (1,7) rectangle ++(1,1);
\fill[decayBlue!15!white] (2,7) rectangle ++(1,1);
\fill[decayBlue!8!white] (3,7) rectangle ++(1,1);
\fill[posWarm!0!white] (4,7) rectangle ++(1,1);
\fill[futureGray] (5,7) rectangle ++(1,1);
\fill[futureGray] (6,7) rectangle ++(1,1);
\fill[futureGray] (7,7) rectangle ++(1,1);
\fill[futureGray] (8,7) rectangle ++(1,1);
\fill[futureGray] (9,7) rectangle ++(1,1);
\fill[futureGray] (10,7) rectangle ++(1,1);
\fill[futureGray] (11,7) rectangle ++(1,1);
\fill[decayBlue!39!white] (0,6) rectangle ++(1,1);
\fill[decayBlue!31!white] (1,6) rectangle ++(1,1);
\fill[decayBlue!23!white] (2,6) rectangle ++(1,1);
\fill[decayBlue!15!white] (3,6) rectangle ++(1,1);
\fill[decayBlue!8!white] (4,6) rectangle ++(1,1);
\fill[posWarm!0!white] (5,6) rectangle ++(1,1);
\fill[futureGray] (6,6) rectangle ++(1,1);
\fill[futureGray] (7,6) rectangle ++(1,1);
\fill[futureGray] (8,6) rectangle ++(1,1);
\fill[futureGray] (9,6) rectangle ++(1,1);
\fill[futureGray] (10,6) rectangle ++(1,1);
\fill[futureGray] (11,6) rectangle ++(1,1);
\fill[decayBlue!46!white] (0,5) rectangle ++(1,1);
\fill[decayBlue!39!white] (1,5) rectangle ++(1,1);
\fill[decayBlue!31!white] (2,5) rectangle ++(1,1);
\fill[decayBlue!23!white] (3,5) rectangle ++(1,1);
\fill[decayBlue!15!white] (4,5) rectangle ++(1,1);
\fill[decayBlue!8!white] (5,5) rectangle ++(1,1);
\fill[posWarm!0!white] (6,5) rectangle ++(1,1);
\fill[futureGray] (7,5) rectangle ++(1,1);
\fill[futureGray] (8,5) rectangle ++(1,1);
\fill[futureGray] (9,5) rectangle ++(1,1);
\fill[futureGray] (10,5) rectangle ++(1,1);
\fill[futureGray] (11,5) rectangle ++(1,1);
\fill[decayBlue!54!white] (0,4) rectangle ++(1,1);
\fill[decayBlue!46!white] (1,4) rectangle ++(1,1);
\fill[decayBlue!39!white] (2,4) rectangle ++(1,1);
\fill[decayBlue!31!white] (3,4) rectangle ++(1,1);
\fill[decayBlue!23!white] (4,4) rectangle ++(1,1);
\fill[decayBlue!15!white] (5,4) rectangle ++(1,1);
\fill[decayBlue!8!white] (6,4) rectangle ++(1,1);
\fill[posWarm!0!white] (7,4) rectangle ++(1,1);
\fill[futureGray] (8,4) rectangle ++(1,1);
\fill[futureGray] (9,4) rectangle ++(1,1);
\fill[futureGray] (10,4) rectangle ++(1,1);
\fill[futureGray] (11,4) rectangle ++(1,1);
\fill[decayBlue!62!white] (0,3) rectangle ++(1,1);
\fill[decayBlue!54!white] (1,3) rectangle ++(1,1);
\fill[decayBlue!46!white] (2,3) rectangle ++(1,1);
\fill[decayBlue!39!white] (3,3) rectangle ++(1,1);
\fill[decayBlue!31!white] (4,3) rectangle ++(1,1);
\fill[decayBlue!23!white] (5,3) rectangle ++(1,1);
\fill[decayBlue!15!white] (6,3) rectangle ++(1,1);
\fill[decayBlue!8!white] (7,3) rectangle ++(1,1);
\fill[posWarm!0!white] (8,3) rectangle ++(1,1);
\fill[futureGray] (9,3) rectangle ++(1,1);
\fill[futureGray] (10,3) rectangle ++(1,1);
\fill[futureGray] (11,3) rectangle ++(1,1);
\fill[decayBlue!70!white] (0,2) rectangle ++(1,1);
\fill[decayBlue!62!white] (1,2) rectangle ++(1,1);
\fill[decayBlue!54!white] (2,2) rectangle ++(1,1);
\fill[decayBlue!46!white] (3,2) rectangle ++(1,1);
\fill[decayBlue!39!white] (4,2) rectangle ++(1,1);
\fill[decayBlue!31!white] (5,2) rectangle ++(1,1);
\fill[decayBlue!23!white] (6,2) rectangle ++(1,1);
\fill[decayBlue!15!white] (7,2) rectangle ++(1,1);
\fill[decayBlue!8!white] (8,2) rectangle ++(1,1);
\fill[posWarm!0!white] (9,2) rectangle ++(1,1);
\fill[futureGray] (10,2) rectangle ++(1,1);
\fill[futureGray] (11,2) rectangle ++(1,1);
\fill[decayBlue!77!white] (0,1) rectangle ++(1,1);
\fill[decayBlue!70!white] (1,1) rectangle ++(1,1);
\fill[decayBlue!62!white] (2,1) rectangle ++(1,1);
\fill[decayBlue!54!white] (3,1) rectangle ++(1,1);
\fill[decayBlue!46!white] (4,1) rectangle ++(1,1);
\fill[decayBlue!39!white] (5,1) rectangle ++(1,1);
\fill[decayBlue!31!white] (6,1) rectangle ++(1,1);
\fill[decayBlue!23!white] (7,1) rectangle ++(1,1);
\fill[decayBlue!15!white] (8,1) rectangle ++(1,1);
\fill[decayBlue!8!white] (9,1) rectangle ++(1,1);
\fill[posWarm!0!white] (10,1) rectangle ++(1,1);
\fill[futureGray] (11,1) rectangle ++(1,1);
\fill[decayBlue!85!white] (0,0) rectangle ++(1,1);
\fill[decayBlue!77!white] (1,0) rectangle ++(1,1);
\fill[decayBlue!70!white] (2,0) rectangle ++(1,1);
\fill[decayBlue!62!white] (3,0) rectangle ++(1,1);
\fill[decayBlue!54!white] (4,0) rectangle ++(1,1);
\fill[decayBlue!46!white] (5,0) rectangle ++(1,1);
\fill[decayBlue!39!white] (6,0) rectangle ++(1,1);
\fill[decayBlue!31!white] (7,0) rectangle ++(1,1);
\fill[decayBlue!23!white] (8,0) rectangle ++(1,1);
\fill[decayBlue!15!white] (9,0) rectangle ++(1,1);
\fill[decayBlue!8!white] (10,0) rectangle ++(1,1);
\fill[posWarm!0!white] (11,0) rectangle ++(1,1);
\draw[step=1,draw=black!20,line width=0.25pt] (0,0) grid (12,12);
\draw[draw=black!70,line width=0.65pt] (0,0) rectangle (12,12);
\node[font=\small\bfseries] at (6.0,12.85) {ALiBi};
\node[font=\scriptsize,text=black!75,anchor=east,rotate=90] at (0.5,-0.15) {the};
\node[font=\scriptsize,text=black!75,anchor=east,rotate=90] at (1.5,-0.15) {key};
\node[font=\scriptsize,text=black!75,anchor=east,rotate=90] at (2.5,-0.15) {is};
\node[font=\scriptsize,text=needleRed,anchor=east,rotate=90] at (3.5,-0.15) {73};
\node[font=\scriptsize,text=black!75,anchor=east,rotate=90] at (4.5,-0.15) {.};
\node[font=\scriptsize,text=black!75,anchor=east,rotate=90] at (5.5,-0.15) {sky};
\node[font=\scriptsize,text=black!75,anchor=east,rotate=90] at (6.5,-0.15) {is};
\node[font=\scriptsize,text=black!75,anchor=east,rotate=90] at (7.5,-0.15) {blue};
\node[font=\scriptsize,text=black!75,anchor=east,rotate=90] at (8.5,-0.15) {.};
\node[font=\scriptsize,text=black!75,anchor=east,rotate=90] at (9.5,-0.15) {key};
\node[font=\scriptsize,text=black!75,anchor=east,rotate=90] at (10.5,-0.15) {is};
\node[font=\scriptsize,text=black!75,anchor=east,rotate=90] at (11.5,-0.15) {?};
\end{scope}
\node[font=\Large,text=black!70] at (8.32cm,1.80cm) {$\odot$};
\begin{scope}[xshift=8.70cm,x=0.3cm,y=0.3cm]
\fill[deltaTeal!58!white] (0,11) rectangle ++(1,1);
\fill[deltaTeal!46!white] (0,10) rectangle ++(1,1);
\fill[deltaTeal!69!white] (0,9) rectangle ++(1,1);
\fill[deltaTeal!29!white] (0,8) rectangle ++(1,1);
\fill[deltaTeal!58!white] (0,7) rectangle ++(1,1);
\fill[deltaTeal!0!white] (0,6) rectangle ++(1,1);
\fill[deltaTeal!40!white] (0,5) rectangle ++(1,1);
\fill[deltaTeal!75!white] (0,4) rectangle ++(1,1);
\fill[deltaTeal!52!white] (0,3) rectangle ++(1,1);
\fill[deltaTeal!0!white] (0,2) rectangle ++(1,1);
\fill[deltaTeal!63!white] (0,1) rectangle ++(1,1);
\fill[deltaTeal!0!white] (0,0) rectangle ++(1,1);
\draw[step=1,draw=black!20,line width=0.25pt] (0,0) grid (1,12);
\draw[draw=black!70,line width=0.65pt] (0,0) rectangle (1,12);
\node[font=\small] at (0.5,12.85) {$\delta_i$};
\node[font=\scriptsize,text=black!70,align=center,anchor=north] at (0.5,-0.25) {per-query\\scale};
\end{scope}
\node[font=\Large,text=black!70] at (9.38cm,1.80cm) {$=$};
\begin{scope}[xshift=9.75cm,x=0.3cm,y=0.3cm]
\fill[decayBlue!10!white] (0,11) rectangle ++(1,1);
\fill[futureGray] (1,11) rectangle ++(1,1);
\fill[futureGray] (2,11) rectangle ++(1,1);
\fill[futureGray] (3,11) rectangle ++(1,1);
\fill[futureGray] (4,11) rectangle ++(1,1);
\fill[futureGray] (5,11) rectangle ++(1,1);
\fill[futureGray] (6,11) rectangle ++(1,1);
\fill[futureGray] (7,11) rectangle ++(1,1);
\fill[futureGray] (8,11) rectangle ++(1,1);
\fill[futureGray] (9,11) rectangle ++(1,1);
\fill[futureGray] (10,11) rectangle ++(1,1);
\fill[futureGray] (11,11) rectangle ++(1,1);
\fill[decayBlue!8!white] (0,10) rectangle ++(1,1);
\fill[posWarm!4!white] (1,10) rectangle ++(1,1);
\fill[futureGray] (2,10) rectangle ++(1,1);
\fill[futureGray] (3,10) rectangle ++(1,1);
\fill[futureGray] (4,10) rectangle ++(1,1);
\fill[futureGray] (5,10) rectangle ++(1,1);
\fill[futureGray] (6,10) rectangle ++(1,1);
\fill[futureGray] (7,10) rectangle ++(1,1);
\fill[futureGray] (8,10) rectangle ++(1,1);
\fill[futureGray] (9,10) rectangle ++(1,1);
\fill[futureGray] (10,10) rectangle ++(1,1);
\fill[futureGray] (11,10) rectangle ++(1,1);
\fill[decayBlue!9!white] (0,9) rectangle ++(1,1);
\fill[decayBlue!7!white] (1,9) rectangle ++(1,1);
\fill[decayBlue!1!white] (2,9) rectangle ++(1,1);
\fill[futureGray] (3,9) rectangle ++(1,1);
\fill[futureGray] (4,9) rectangle ++(1,1);
\fill[futureGray] (5,9) rectangle ++(1,1);
\fill[futureGray] (6,9) rectangle ++(1,1);
\fill[futureGray] (7,9) rectangle ++(1,1);
\fill[futureGray] (8,9) rectangle ++(1,1);
\fill[futureGray] (9,9) rectangle ++(1,1);
\fill[futureGray] (10,9) rectangle ++(1,1);
\fill[futureGray] (11,9) rectangle ++(1,1);
\fill[decayBlue!17!white] (0,8) rectangle ++(1,1);
\fill[decayBlue!2!white] (1,8) rectangle ++(1,1);
\fill[posWarm!4!white] (2,8) rectangle ++(1,1);
\fill[decayBlue!7!white] (3,8) rectangle ++(1,1);
\fill[futureGray] (4,8) rectangle ++(1,1);
\fill[futureGray] (5,8) rectangle ++(1,1);
\fill[futureGray] (6,8) rectangle ++(1,1);
\fill[futureGray] (7,8) rectangle ++(1,1);
\fill[futureGray] (8,8) rectangle ++(1,1);
\fill[futureGray] (9,8) rectangle ++(1,1);
\fill[futureGray] (10,8) rectangle ++(1,1);
\fill[futureGray] (11,8) rectangle ++(1,1);
\fill[decayBlue!22!white] (0,7) rectangle ++(1,1);
\fill[decayBlue!26!white] (1,7) rectangle ++(1,1);
\fill[decayBlue!16!white] (2,7) rectangle ++(1,1);
\fill[decayBlue!17!white] (3,7) rectangle ++(1,1);
\fill[posWarm!10!white] (4,7) rectangle ++(1,1);
\fill[futureGray] (5,7) rectangle ++(1,1);
\fill[futureGray] (6,7) rectangle ++(1,1);
\fill[futureGray] (7,7) rectangle ++(1,1);
\fill[futureGray] (8,7) rectangle ++(1,1);
\fill[futureGray] (9,7) rectangle ++(1,1);
\fill[futureGray] (10,7) rectangle ++(1,1);
\fill[futureGray] (11,7) rectangle ++(1,1);
\fill[decayBlue!8!white] (0,6) rectangle ++(1,1);
\fill[posWarm!13!white] (1,6) rectangle ++(1,1);
\fill[posWarm!13!white] (2,6) rectangle ++(1,1);
\fill[posWarm!3!white] (3,6) rectangle ++(1,1);
\fill[posWarm!21!white] (4,6) rectangle ++(1,1);
\fill[decayBlue!7!white] (5,6) rectangle ++(1,1);
\fill[futureGray] (6,6) rectangle ++(1,1);
\fill[futureGray] (7,6) rectangle ++(1,1);
\fill[futureGray] (8,6) rectangle ++(1,1);
\fill[futureGray] (9,6) rectangle ++(1,1);
\fill[futureGray] (10,6) rectangle ++(1,1);
\fill[futureGray] (11,6) rectangle ++(1,1);
\fill[decayBlue!25!white] (0,5) rectangle ++(1,1);
\fill[decayBlue!20!white] (1,5) rectangle ++(1,1);
\fill[decayBlue!33!white] (2,5) rectangle ++(1,1);
\fill[decayBlue!20!white] (3,5) rectangle ++(1,1);
\fill[decayBlue!21!white] (4,5) rectangle ++(1,1);
\fill[decayBlue!13!white] (5,5) rectangle ++(1,1);
\fill[decayBlue!7!white] (6,5) rectangle ++(1,1);
\fill[futureGray] (7,5) rectangle ++(1,1);
\fill[futureGray] (8,5) rectangle ++(1,1);
\fill[futureGray] (9,5) rectangle ++(1,1);
\fill[futureGray] (10,5) rectangle ++(1,1);
\fill[futureGray] (11,5) rectangle ++(1,1);
\fill[decayBlue!59!white] (0,4) rectangle ++(1,1);
\fill[decayBlue!55!white] (1,4) rectangle ++(1,1);
\fill[decayBlue!57!white] (2,4) rectangle ++(1,1);
\fill[decayBlue!39!white] (3,4) rectangle ++(1,1);
\fill[decayBlue!25!white] (4,4) rectangle ++(1,1);
\fill[decayBlue!31!white] (5,4) rectangle ++(1,1);
\fill[decayBlue!5!white] (6,4) rectangle ++(1,1);
\fill[decayBlue!3!white] (7,4) rectangle ++(1,1);
\fill[futureGray] (8,4) rectangle ++(1,1);
\fill[futureGray] (9,4) rectangle ++(1,1);
\fill[futureGray] (10,4) rectangle ++(1,1);
\fill[futureGray] (11,4) rectangle ++(1,1);
\fill[decayBlue!54!white] (0,3) rectangle ++(1,1);
\fill[decayBlue!56!white] (1,3) rectangle ++(1,1);
\fill[decayBlue!42!white] (2,3) rectangle ++(1,1);
\fill[decayBlue!44!white] (3,3) rectangle ++(1,1);
\fill[decayBlue!28!white] (4,3) rectangle ++(1,1);
\fill[decayBlue!20!white] (5,3) rectangle ++(1,1);
\fill[decayBlue!7!white] (6,3) rectangle ++(1,1);
\fill[decayBlue!10!white] (7,3) rectangle ++(1,1);
\fill[decayBlue!12!white] (8,3) rectangle ++(1,1);
\fill[futureGray] (9,3) rectangle ++(1,1);
\fill[futureGray] (10,3) rectangle ++(1,1);
\fill[futureGray] (11,3) rectangle ++(1,1);
\fill[decayBlue!3!white] (0,2) rectangle ++(1,1);
\fill[posWarm!57!white] (1,2) rectangle ++(1,1);
\fill[posWarm!21!white] (2,2) rectangle ++(1,1);
\fill[decayBlue!3!white] (3,2) rectangle ++(1,1);
\fill[decayBlue!4!white] (4,2) rectangle ++(1,1);
\fill[decayBlue!4!white] (5,2) rectangle ++(1,1);
\fill[decayBlue!0!white] (6,2) rectangle ++(1,1);
\fill[decayBlue!10!white] (7,2) rectangle ++(1,1);
\fill[posWarm!2!white] (8,2) rectangle ++(1,1);
\fill[posWarm!21!white] (9,2) rectangle ++(1,1);
\fill[futureGray] (10,2) rectangle ++(1,1);
\fill[futureGray] (11,2) rectangle ++(1,1);
\fill[decayBlue!74!white] (0,1) rectangle ++(1,1);
\fill[decayBlue!68!white] (1,1) rectangle ++(1,1);
\fill[decayBlue!46!white] (2,1) rectangle ++(1,1);
\fill[decayBlue!52!white] (3,1) rectangle ++(1,1);
\fill[decayBlue!43!white] (4,1) rectangle ++(1,1);
\fill[decayBlue!49!white] (5,1) rectangle ++(1,1);
\fill[decayBlue!34!white] (6,1) rectangle ++(1,1);
\fill[decayBlue!29!white] (7,1) rectangle ++(1,1);
\fill[decayBlue!23!white] (8,1) rectangle ++(1,1);
\fill[decayBlue!7!white] (9,1) rectangle ++(1,1);
\fill[decayBlue!5!white] (10,1) rectangle ++(1,1);
\fill[futureGray] (11,1) rectangle ++(1,1);
\fill[posWarm!4!white] (0,0) rectangle ++(1,1);
\fill[decayBlue!10!white] (1,0) rectangle ++(1,1);
\fill[decayBlue!1!white] (2,0) rectangle ++(1,1);
\fill[posWarm!85!white] (3,0) rectangle ++(1,1);
\fill[posWarm!11!white] (4,0) rectangle ++(1,1);
\fill[decayBlue!10!white] (5,0) rectangle ++(1,1);
\fill[decayBlue!8!white] (6,0) rectangle ++(1,1);
\fill[posWarm!1!white] (7,0) rectangle ++(1,1);
\fill[decayBlue!2!white] (8,0) rectangle ++(1,1);
\fill[posWarm!8!white] (9,0) rectangle ++(1,1);
\fill[decayBlue!4!white] (10,0) rectangle ++(1,1);
\fill[decayBlue!8!white] (11,0) rectangle ++(1,1);
\draw[step=1,draw=black!20,line width=0.25pt] (0,0) grid (12,12);
\draw[draw=black!70,line width=0.65pt] (0,0) rectangle (12,12);
\draw[draw=needleRed,line width=1.1pt] (3,0) rectangle ++(1,1);
\node[font=\small\bfseries] at (6.0,12.85) {Logits};
\node[font=\scriptsize,text=black!75,anchor=east,rotate=90] at (0.5,-0.15) {the};
\node[font=\scriptsize,text=black!75,anchor=west] at (12.15,11.5) {the};
\node[font=\scriptsize,text=black!75,anchor=east,rotate=90] at (1.5,-0.15) {key};
\node[font=\scriptsize,text=black!75,anchor=west] at (12.15,10.5) {key};
\node[font=\scriptsize,text=black!75,anchor=east,rotate=90] at (2.5,-0.15) {is};
\node[font=\scriptsize,text=black!75,anchor=west] at (12.15,9.5) {is};
\node[font=\scriptsize,text=needleRed,anchor=east,rotate=90] at (3.5,-0.15) {73};
\node[font=\scriptsize,text=black!75,anchor=west] at (12.15,8.5) {73};
\node[font=\scriptsize,text=black!75,anchor=east,rotate=90] at (4.5,-0.15) {.};
\node[font=\scriptsize,text=black!75,anchor=west] at (12.15,7.5) {.};
\node[font=\scriptsize,text=black!75,anchor=east,rotate=90] at (5.5,-0.15) {sky};
\node[font=\scriptsize,text=black!75,anchor=west] at (12.15,6.5) {sky};
\node[font=\scriptsize,text=black!75,anchor=east,rotate=90] at (6.5,-0.15) {is};
\node[font=\scriptsize,text=black!75,anchor=west] at (12.15,5.5) {is};
\node[font=\scriptsize,text=black!75,anchor=east,rotate=90] at (7.5,-0.15) {blue};
\node[font=\scriptsize,text=black!75,anchor=west] at (12.15,4.5) {blue};
\node[font=\scriptsize,text=black!75,anchor=east,rotate=90] at (8.5,-0.15) {.};
\node[font=\scriptsize,text=black!75,anchor=west] at (12.15,3.5) {.};
\node[font=\scriptsize,text=black!75,anchor=east,rotate=90] at (9.5,-0.15) {key};
\node[font=\scriptsize,text=black!75,anchor=west] at (12.15,2.5) {key};
\node[font=\scriptsize,text=black!75,anchor=east,rotate=90] at (10.5,-0.15) {is};
\node[font=\scriptsize,text=black!75,anchor=west] at (12.15,1.5) {is};
\node[font=\scriptsize,text=black!75,anchor=east,rotate=90] at (11.5,-0.15) {?};
\node[font=\scriptsize,text=needleRed,anchor=west] at (12.15,0.5) {?};
\end{scope}
\end{tikzpicture}